\documentclass[10pt,twocolumn,letterpaper]{article}

\usepackage{cvpr}

\usepackage{array}
\definecolor{cvprblue}{rgb}{0.21,0.49,0.74}
\usepackage[breaklinks,colorlinks,allcolors=cvprblue]{hyperref}

\title{CoPlan: Interactive Floorplan Co-Design with Structured Spatial Reasoning and Adaptive Memory}

\author{
Mingchen Gao\textsuperscript{1,2}\textsuperscript{*},
Tianyou Bai\textsuperscript{1,3}\textsuperscript{*},
Zixiang Zhang\textsuperscript{1,4},
Cheng-Lin Liu\textsuperscript{1,2,3},
Yan-Ming Zhang\textsuperscript{1,2,3}
\\
\textsuperscript{1}Institute of Automation, Chinese Academy of Sciences \\
\textsuperscript{2}School of Artificial Intelligence, University of Chinese Academy of Sciences \\
\textsuperscript{3}School of Advanced Interdisciplinary Sciences, University of Chinese Academy of Sciences \\
\textsuperscript{4}ShanghaiTech University
}

\begin{document}
\maketitle
\begin{abstract}
Floorplan design involves repeated discussions between users and designers as they clarify requirements and revise layouts together. We refer to this process as interactive floorplan co-design. Each revision must satisfy the latest request, preserve compatible earlier requirements, and coordinate changes to room geometry and openings. Existing methods perform well on generation and reconstruction but struggle to follow evolving instructions. To address this gap, we introduce CoPlan, a training-free large language model (LLM) workflow. Its Geometry-Semantics-Feedback Representation (GSFR) links instances, relations, and intentions to geometric checks and localized feedback, supporting relational reasoning and instance-level revisions. To reconcile evolving requirements and reuse applicable experience, Adaptive Spatial Memory (ASM) maintains active requirements, records unresolved conflicts for clarification, and consolidates validation-backed experience into conditional lessons. For floorplan evaluation, previous studies use IoU and FID to assess overlap and visual similarity, and graph edit distance (GED) to compare connectivity. These metrics do not directly evaluate requirement satisfaction or geometric validity, and connectivity agreement alone does not establish functional usability. We therefore introduce the Interactive Floorplan Co-Design (IFCD) benchmark and a reference-free evaluation framework covering these dimensions. On RPLAN and CubiCasa5K, CoPlan improves requested-edit satisfaction, retention, and functional usability over the evaluated LLM baselines. CoPlan also achieves the highest generation IoU among the evaluated LLM methods.
\end{abstract}

\section{Introduction}
\label{sec:intro}

In interactive floorplan co-design, users and architects develop layouts, review proposals, and refine requirements through discussion. Enlarging a bedroom may require moving its partition and door while preserving the kitchen location and other compatible requirements.

Prior work has advanced floorplan generation through spatially constrained and language-guided methods. Graph2Plan and HouseDiffusion generate layouts from spatial constraints~\cite{hu2020graph2plan,shabani2023housediffusion}, while Tell2Design and HouseTune connect language to generation~\cite{leng2023tell2design,zong2026housetune}. ChatHouseDiffusion and CARD extend these capabilities to editing and agent coordination~\cite{qin2024chathousediffusion,zeng2025card}. Handling successive instructions remains challenging because each revision must satisfy the latest request, retain compatible requirements, and replace corrected conditions while maintaining geometric consistency.

Reliable revision therefore requires linking design intent, affected spatial objects, and geometric checks. A change to one room can invalidate neighboring boundaries or openings, motivating an explicit representation that connects semantic relationships to localized revision feedback.

Retrieval and agent memory supply design precedents and reusable experience~\cite{hu2020graph2plan,zhao2024expel,xu2025amem, bai2026end}. Using this knowledge in co-design requires reconciling corrections with earlier requirements and selecting advice applicable to the current layout, while giving explicit instructions priority over learned guidance.

We introduce \textbf{CoPlan}, a training-free workflow based on large language models (LLMs) for generation and interactive co-design. Its \textbf{Geometry-Semantics-Feedback Representation (GSFR)} links spatial instances, relations, and design intentions to reconstructable geometry and localized revision feedback. Planning, refinement, and validation share this representation to coordinate edits and check active requirements. To reconcile new instructions with earlier requirements and reuse applicable experience, we introduce \textbf{Adaptive Spatial Memory (ASM)}. It replaces superseded requirements, preserves compatible constraints, and records unresolved conflicts for clarification. ASM recalls relevant revision evidence and applicable advice, prioritizing explicit requirements; reference retrieval informs unspecified choices (Section 4).

Evaluating these revisions requires assessing requirement compliance and spatial quality. Common metrics measure reference similarity through room overlap (intersection over union, IoU) and image-feature distributions (Fréchet inception distance, FID). When an updated brief admits several valid layouts, reference similarity does not directly establish requirement compliance, geometric validity, or functional usability~\cite{zeng2025metrics,hillier1984space}.

To address the mismatch between reference similarity and co-design goals, we introduce the Interactive Floorplan Co-Design (IFCD) benchmark and a reference-free framework separating \textbf{requirement satisfaction}, \textbf{geometric validity}, and \textbf{functional usability} (Section 5). Acceptability combines requested-edit satisfaction, requirement retention, and geometric validity; usability measures functional quality.

Our contributions are threefold:

\begin{enumerate}
\item We introduce CoPlan for training-free generation and interactive co-design. GSFR links spatial instances, relations, and intentions to geometric checks and localized feedback.
\item We introduce ASM to reconcile requirements, extract reusable lessons, and recall applicable guidance, handling corrections and conflicts while prioritizing explicit instructions.
\item We introduce the Interactive Floorplan Co-Design (IFCD) benchmark for interactive floorplan revision, together with a reference-free evaluation framework for requirement satisfaction, geometric validity, and functional usability.
\end{enumerate}

\section{Related Work}
\label{sec:related-work}

\begin{table*}[t]
\centering
\caption{Mechanisms for spatial revision, requirement management, and experience reuse in floorplan methods.}
\label{tab:method-comparison}
\footnotesize
\setlength{\tabcolsep}{2pt}
\renewcommand{\arraystretch}{1.08}
\begin{tabular}{@{}>{\raggedright\arraybackslash}p{\dimexpr0.245\textwidth-1.5\tabcolsep\relax}>{\raggedright\arraybackslash}p{\dimexpr0.285\textwidth-1.5\tabcolsep\relax}>{\raggedright\arraybackslash}p{\dimexpr0.255\textwidth-1.5\tabcolsep\relax}>{\raggedright\arraybackslash}p{\dimexpr0.215\textwidth-1.5\tabcolsep\relax}@{}}
\toprule
Method & Spatial revision mechanism & Requirement management & Cross-task experience \\
\midrule
FMLM~\cite{shiohara2026fml} & Markup completion; constrained decoding & Supplied conditions & NR \\
\addlinespace[2pt]
HouseMind~\cite{qin2026housemind} & Room-token editing; validation-triggered regeneration & Instruction context & NR \\
\addlinespace[2pt]
ChatHouse\-Diffusion~\cite{qin2024chathousediffusion} & Prompt-guided graph edits & Previous layout and new instruction & NR \\
\addlinespace[2pt]
CARD~\cite{zeng2025card} & Cross-modal auditing and revision & User-requirements database & Retrieved user cases \\
\addlinespace[2pt]
ChatAssist\-Design~\cite{li2026chatassistdesign} & Local vector diffusion & Dialogue and design-state management & NR \\
\midrule
\textbf{CoPlan} & \textbf{Instance-linked spatial feedback} & \textbf{Versioned requirement reconciliation} & \textbf{Reviewed conditional lessons} \\
\bottomrule
\end{tabular}\par
\smallskip
\raggedright NR: not reported.
\end{table*}

\subsection{Conditional and Language-Guided Floorplan Generation}

Floorplan generation spans constraint-based optimization~\cite{merrell2010layouts} and learned raster or vector models~\cite{wu2019rplan}. Graph2Plan~\cite{hu2020graph2plan} combines boundary and graph conditions with retrieval and editing; House-GAN++~\cite{nauata2021houseganpp} refines room masks, and HouseDiffusion~\cite{shabani2023housediffusion} generates polygons from connectivity. FMLM~\cite{shiohara2026fml} unifies generation and partial-layout completion through a shared markup grammar.

Tell2Design~\cite{leng2023tell2design} benchmarks language-guided generation; HouseTune~\cite{zong2026housetune} combines LLM initialization with diffusion refinement; HouseMind~\cite{qin2026housemind} uses room-instance tokens for understanding, generation, and editing. Table~\ref{tab:method-comparison} compares mechanisms for spatial revision, requirement management, and experience reuse. Interactive co-design further requires replacing superseded requirements while preserving compatible ones as users revise their decisions.

\subsection{Agentic Editing, Retrieval, and Memory}

iPLAN~\cite{he2022iplan} incorporates designer guidance; ChatHouseDiffusion~\cite{qin2024chathousediffusion} and ChatAssistDesign~\cite{li2026chatassistdesign} support prompt-guided or conversational edits. Agent frameworks combine reasoning, tools, and feedback-driven revision~\cite{yao2023react,madaan2023selfrefine,shinn2023reflexion}; CARD~\cite{zeng2025card} coordinates language agents with cross-modal generation and editing.

Graph2Plan~\cite{hu2020graph2plan} retrieves design precedents, while agent memory retains earlier decisions~\cite{shinn2023reflexion}. ExpeL~\cite{zhao2024expel} extracts reusable insights, and A-MEM~\cite{xu2025amem} organizes interconnected memories. Multi-turn studies show that strong single-turn performance can deteriorate when requirements arrive incrementally or user intent changes~\cite{laban2026lost,tack2026intent}. To preserve compatible requirements as instructions change, CoPlan links spatial feedback with memory that separates active requirements from conditional guidance.

\subsection{Evaluating Floorplan Validity and Functional Organization}

IoU measures overlap between generated and reference room regions~\cite{hu2020graph2plan}; VectorFloorSeg~\cite{yang2023vectorfloorseg} reports mean IoU (mIoU). FID compares image-feature distributions of generated and real floorplans~\cite{heusel2017fid}. Graph edit distance (GED) measures the edits needed to align generated and target room-connectivity graphs~\cite{shabani2023housediffusion}. Dedicated floorplan evaluation~\cite{zeng2025metrics} also examines architectural properties, while space-syntax and centrality measures~\cite{hillier1984space,freeman1977betweenness} characterize spatial organization and circulation. However, reference similarity can penalize valid redesigns and does not directly measure compliance with evolving requirements, while topology alone does not establish functional usability. CoPlan therefore evaluates requirement satisfaction, geometric validity, and functional usability separately.

\section{Task Formulation}
\label{sec:task-formulation}

Let \(B\) denote the building footprint, \(t\) the user-instruction turn, \(C_t\) the active requirements, and \(\widehat F_t\) the returned floorplan. The workflow operator \(\operatorname{CoPlan}\) produces the initial plan \(\widehat F_0=\operatorname{CoPlan}(B,C_0)\) from the initial requirements \(C_0\). For each subsequent turn, let \(H_t\) denote the interaction history, \(\Delta_t^-\) the explicitly superseded requirements, and \(\Delta_t^+\) the new or replacement requirements. At each turn, CoPlan updates the active requirements and revises the retained candidate:
\[
\begin{aligned}
C_t&=(C_{t-1}\setminus\Delta_t^-)\cup\Delta_t^+,\\
\widehat F_t&=\operatorname{CoPlan}(B,C_t,\widehat F_{t-1},H_t).
\end{aligned}
\]
Compatible requirements persist. The revised plan should satisfy current user needs while maintaining spatial quality. Section 5 defines acceptability as a graded measure of requirement satisfaction, retention, and geometric validity, and reports functional usability separately.

Generation and co-design share the same revision operators, with co-design additionally incorporating user review. Target layouts provide evaluation references within the set of valid solutions to a brief.
\section{Method}
\label{sec:method}

\begin{figure*}[t]
\centering
\includegraphics[width=\textwidth]{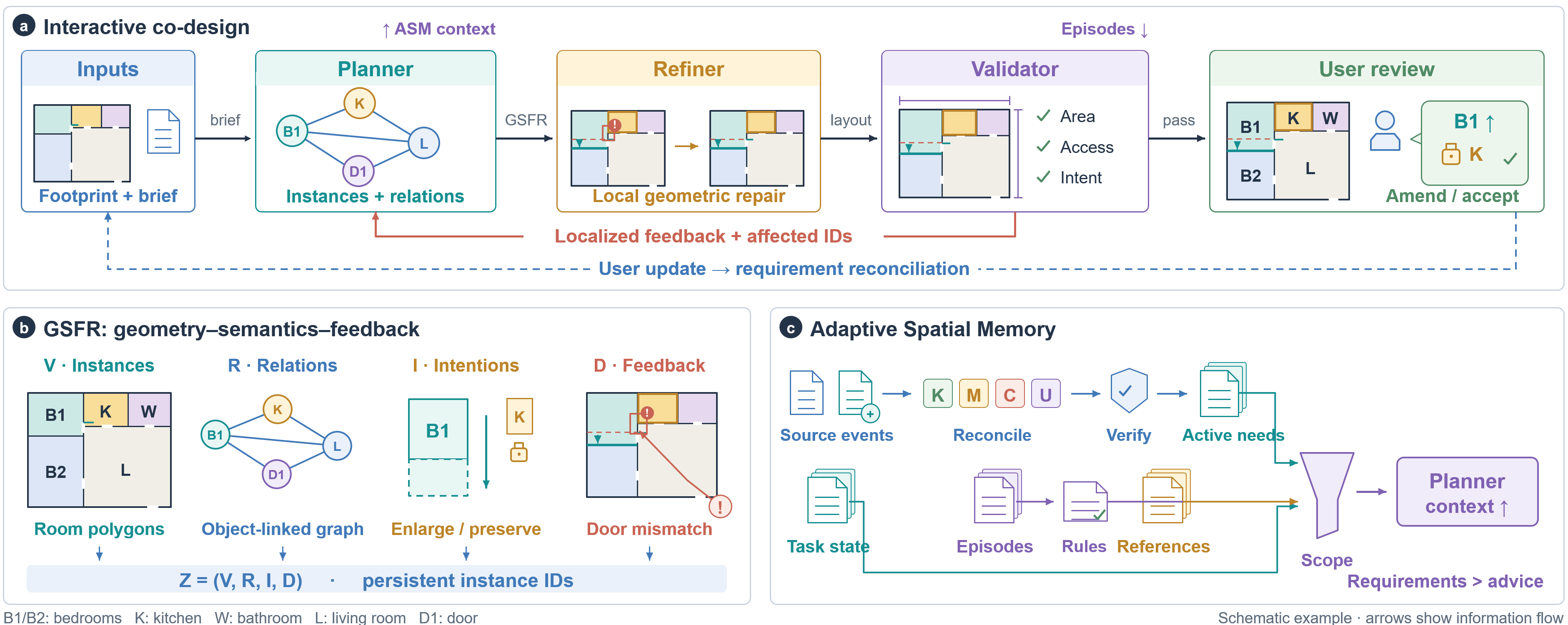}
\caption{Overview of CoPlan. (a) Interactive co-design through planning, refinement, validation, and user review. (b) GSFR links instances, relations, intentions, and localized feedback through persistent instance identifiers. (c) Adaptive Spatial Memory reconciles requirements and supplies scoped planning context from task state, episodes, rules, and references.}
\label{fig:codesign-workflow}
\end{figure*}

Figure~\ref{fig:codesign-workflow} provides an overview of CoPlan. Floorplan revisions must preserve consistency between design intent and geometry as requirements change. CoPlan therefore makes both explicit through its \textbf{Geometry-Semantics-Feedback Representation (GSFR)} (Section 4.1). CoPlan uses pretrained LLMs without parameter updates, while ASM learns by storing and revising experience records.

Generation and co-design share the Planner, Refiner, and Validator workflow (Section 4.2), supported by \textbf{Adaptive Spatial Memory (ASM)} for active requirements and reusable knowledge (Section 4.3).

\subsection{Geometry-Semantics-Feedback Representation}

\textbf{Representation.} Let \(k\) index candidate revisions. GSFR organizes the design state \(\mathcal Z_k\) into four components. Spatial instances \(\mathcal V_k\) carry persistent identifiers and reconstructable geometry. Relations \(\mathcal R_k\) describe adjacency, containment, and connectivity between instances. Intentions \(\mathcal I_k\) specify intended functions, placements, and decisions to preserve or change. Localized feedback \(\mathcal D_k\) associates geometric and requirement violations with the affected instances. Together, these components form \(\mathcal Z_k=(\mathcal V_k,\mathcal R_k,\mathcal I_k,\mathcal D_k)\).

\textbf{Example.} The excerpts show a room record and a separate validation message for the balcony.

\begingroup
\footnotesize
\begin{verbatim}
"elements":
  "type": "room", "id": "second_room",
  "geometry":
    "shape": "rectangle",
    "bbox": [0, 1800, 5700, 5700],
  "semantics":
    "function": "second_room",
    "location": "left-top",
    "adjacent": ["kitchen", "living_room"],
    "direction": "kitchen": "east",
                 "living_room": "south/east",
"feedback":
  "instance_id": "balcony",
  "issue": "improper_aspect_ratio",
  "measured_aspect_ratio": 4.82,
  "correction":
    "action": "extend_height",
    "preserve": "living_room"
\end{verbatim}
\endgroup

\subsection{Co-Design Pipeline}

Generation and co-design share an inner loop for candidate revision. Co-design adds an outer loop in which user review updates the requirements.

At revision \(k\), let \(t=t(k)\) denote the instruction turn, \(M_k\) the planning memory context, and \(\mathcal Z_k\), \(\widetilde{\mathcal Z}_k\), and \(\overline{\mathcal Z}_k\) the current, proposed, and refined states. The prompted LLM agents \(\operatorname{Planner}\) and \(\operatorname{Refiner}\) produce these states~\cite{yao2023react,madaan2023selfrefine}:
\[
\begin{aligned}
\widetilde{\mathcal Z}_k
 &=\operatorname{Planner}(\mathcal Z_k;B,C_t,H_t,M_k),\\
\overline{\mathcal Z}_k
 &=\operatorname{Refiner}(\widetilde{\mathcal Z}_k;B,C_t).
\end{aligned}
\]
The Planner proposes instances, relations, and intentions. The Refiner corrects syntax and local geometric and semantic inconsistencies while preserving the requested room program and edits. Larger changes to room partitions return to the Planner.

The LLM Validator assesses active requirements, geometry, and functional defects using the refined candidate, confirmed decisions, rendered views, deterministic spatial measurements, and applicable deterministic requirement checks. It reports defects and affected instances without editing geometry. Its feedback joins the refined instances, relations, and intentions in the next state (see supplementary material); refinement or execution errors also guide planning. Private benchmark predicates, targets, and scores remain outside the loop.

User amendments trigger requirement reconciliation and revision of the retained candidate. The Planner may retrieve evidence, clarify, revise, accept, or stop. Acceptance requires current-version validation with no blocking errors or pending review; budget exhaustion is recorded separately. The supplementary material specifies measurement inputs and stopping conditions.

\subsection{Adaptive Spatial Memory}

To distinguish evolving requirements from reusable guidance, ASM separates active requirements, revision episodes, conditional lessons, and reference layouts. Episodes record candidate revisions and feedback; lessons summarize reusable guidance; references inform unspecified choices. A design task comprises an initial brief and its revisions; approved lessons can transfer across independent tasks.

\textbf{Requirement reconciliation.} The Memory Manager LLM interprets corrections and marks each previous requirement for preservation, modification, cancellation, or clarification. A deterministic admission filter requires a cited source, an exact instruction quotation, and a newer instruction version for each replacement. Unresolved conflicts remain available for clarification. Fixed workflow constraints, including the output schema and geometric-validity rules, take precedence over user requirements, which take precedence over advisory knowledge. Planning context separates active requirements, conflicts, applicable approved lessons, and selected episodes, trimming optional evidence first. Source and instruction-version records preserve the basis for each decision (see supplementary material).

\textbf{Evidence-backed learning.} An asynchronous Memory Manager LLM extracts conditional lessons from revision episodes~\cite{zhao2024expel,xu2025amem}. Deterministic checks enforce structure, provenance, scope, and instruction priorities. After five subsequent tasks, the LLM assesses applicability, counterexamples, and task specificity. A deterministic operator approves lessons applicable across tasks with few counterexamples, rejects those with poor applicability or excessive task specificity, and leaves mixed evidence pending.

During planning, ASM recalls approved lessons according to their applicability and compatibility with the task's corpus, representation, and units. The Planner uses a snapshot frozen at task start. User requirements update immediately, while later lesson reviews leave that snapshot unchanged. The supplementary material specifies the episode fields and review operators.

\textbf{Reference retrieval.} Requirements often leave design choices unspecified. To supply relevant precedents, the Planner retrieves layouts \(\mathcal P_k\) from reference corpus \(\mathcal B\) by room inventory and spatial similarity:
\[
\mathcal P_k=\operatorname{Planner}_{\mathrm{retrieve}}(B,C_t,\mathcal Z_k;\mathcal B).
\]
For unspecified attributes such as bedroom-area ranges, it can ask up to three corpus questions. The Memory Manager measures corpus counts and geometric distributions and returns answers with coverage. These answers inform choices without overriding explicit requirements; the supplementary material gives the query and measurement procedure.

\section{Reference-Free Floorplan Evaluation\texorpdfstring{\\}{ }Framework}
\label{sec:evaluation-framework}

Because different layouts can satisfy the same brief, our reference-free framework evaluates requirement satisfaction, geometric validity, and functional usability from the returned plan and active requirements.

On IFCD, requested-edit satisfaction, retention, geometric validity, acceptability, and functional usability lie in \([0,1]\) (higher is better). Fixed checks and categories define comparison scores; shape and circulation profiles provide additional diagnostics. Failure rate is the fraction of cases without measurable returned plans.

\subsection{Geometric Validity}

We check room validity, positive area, and connectedness. Three area measures quantify room overlap, room area outside the footprint, and footprint area left uncovered by rooms, walls, or shafts. Each is normalized by footprint area; the supplementary material gives the formulas.

Overlap and area outside the footprint count as defects beyond numerical tolerance; uncovered area is descriptive unless an upper limit is specified. We score geometry as returned. Opening checks assess length, referenced instances, full support along the host boundary, and incompatible overlap.

For compared plans \(F\), we fix check families \(\mathcal V^\star\) with normalized scores \(g_j(F)\in[0,1]\). Area-based scores are \(1-\min(1,e_m)\), where \(e_m\) is the normalized area error after tolerance. Room and opening scores are the fractions of passing instances. Geometric validity averages these scores:
\[
G(F)=\frac{1}{|\mathcal V^\star|}\sum_{j\in\mathcal V^\star}g_j(F).
\]
All selected check families must be measurable. We report thresholds, coverage, and scale where required.

The supplementary material gives additional shape and clearance diagnostics. Physical-clearance checks require calibrated scale and width thresholds.

\subsection{Functional Usability}

To assess room access, we form an undirected, unweighted graph from deduplicated, geometrically valid passages. Connections follow annotations or the declared RPLAN adjacency-inference policy. Entry reachability measures the fraction of rooms reachable from an entrance; harmonic accessibility rewards shorter entrance-to-room paths. Circulation intrusion counts room pairs whose paths require private intermediate rooms. The supplementary material gives formulas, additional circulation diagnostics, and the separate declared-connectivity profile.

To distinguish different aspects of functional quality, we group metrics into five categories: accessibility; efficiency (area adequacy, aspect ratio, and circulation share); functional relationships and private-room transit; window availability; and furniture containment, overlap, access, and door clearance. Geometry is assessed separately.

Within each category \(c\), let \(A_c(F)\) contain the enabled metrics with available normalized scores \(s_m(F)\in[0,1]\). Category score \(S_c(F)\) averages these metrics. Experiments use a fixed category set \(\mathcal H^\star\) and equal weights:
\[
\begin{aligned}
S_c(F)&=\frac{1}{|A_c(F)|}\sum_{m\in A_c(F)}s_m(F),\\
U_{\mathrm{exp}}(F)&=\frac{1}{|\mathcal H^\star|}\sum_{c\in\mathcal H^\star}S_c(F).
\end{aligned}
\]
An empty metric set makes its category unavailable; the experimental score requires every selected category to be scorable. Coverage is the fraction of selected categories with scores. Comparisons share evaluation policies and report enabled metrics, passage assumptions, entrances, function groups, thresholds, weights, scale, and coverage. The supplementary material defines the general usability score for partially available evidence.

\subsection{Alignment with User Requirements}

Requirement alignment has two parts: satisfying the requested edit and retaining compatible earlier requirements. We express each requirement as a binary predicate, a check returning one when satisfied and zero otherwise. Let \(\mathcal A_t\) denote predicates for the requested edit and \(\mathcal C_t^{\mathrm{keep}}\) those for requirements retained after explicit supersession. These checks cover annotated counts, placement, areas, and preservation constraints under declared tolerances. Requested-edit satisfaction and retention are the fractions of satisfied predicates:
\[
E_t=\frac{1}{|\mathcal A_t|}\sum_{a\in\mathcal A_t}a(\widehat F_t),\qquad
R_t=\frac{1}{|\mathcal C_t^{\mathrm{keep}}|}\sum_{c\in\mathcal C_t^{\mathrm{keep}}}c(\widehat F_t).
\]
Each fraction is one when its predicate set is empty. Let \(G_t=G(\widehat F_t)\) be the geometric-validity score from Section 5.1. Acceptability combines requested-edit satisfaction, retention, and geometric validity with weights 1, 1, and 2, respectively, balancing geometry against two requirement components:
\[
A_t=\frac{E_t+R_t+2G_t}{4}.
\]

We report requested-edit satisfaction, retention, and geometric validity alongside acceptability, with functional usability assessed separately.

\section{Experiments}
\label{sec:experiments}

\begin{table*}[!t]
\centering
\caption{Editing performance on 200 IFCD cases per dataset with cross-task memory disabled. Scores and failure rate use a 0--1 scale. Failure: fraction of cases without measurable returned plans; Geom. validity: geometric validity; Req. met: requested-edit satisfaction; Prev. req. kept: retention of compatible earlier requirements. Acceptability and usability follow Section 5.}
\label{tab:single-edit}
\scriptsize
\setlength{\tabcolsep}{4pt}
\begin{tabular}{llcccccc}
\toprule
Dataset & Method & Failure $\downarrow$ & Geom. validity $\uparrow$ & Req. met $\uparrow$ & Prev. req. kept $\uparrow$ & Acceptability $\uparrow$ & Usability $\uparrow$ \\
\midrule
RPLAN & DirectEdit & 0.15 & 0.403 & 0.566 & 0.472 & 0.461 & 0.478 \\
 & SelfRefine & 0.12 & 0.544 & 0.598 & 0.546 & 0.558 & 0.532 \\
 & HistoryPlan & 0.11 & 0.679 & 0.737 & 0.585 & 0.670 & 0.641 \\
 & LedgerPlan & 0.08 & 0.751 & 0.755 & 0.631 & 0.722 & 0.730 \\
 & \textbf{CoPlan} & \textbf{0.06} & \textbf{0.875} & \textbf{0.878} & \textbf{0.817} & \textbf{0.861} & \textbf{0.819} \\
\midrule
CubiCasa5K & DirectEdit & 0.23 & 0.302 & 0.548 & 0.505 & 0.414 & 0.446 \\
 & SelfRefine & 0.18 & 0.411 & 0.599 & 0.552 & 0.493 & 0.514 \\
 & HistoryPlan & 0.15 & 0.613 & 0.685 & 0.573 & 0.621 & 0.602 \\
 & LedgerPlan & 0.13 & 0.705 & 0.704 & 0.614 & 0.682 & 0.638 \\
 & \textbf{CoPlan} & \textbf{0.09} & \textbf{0.820} & \textbf{0.846} & \textbf{0.806} & \textbf{0.823} & \textbf{0.741} \\
\bottomrule
\end{tabular}\par
\end{table*}

\subsection{Experimental Setup}

\subsubsection{Datasets}

We convert RPLAN and CubiCasa5K layouts into a common representation of geometry, semantics, and requirements. Each CubiCasa5K floor forms a separate instance, and undefined room functions are excluded. Source and building identifiers separate evaluation cases from retrieved training examples. Eligibility is fixed before comparison.

\textbf{IFCD construction.} We construct 200 cases per dataset, half using original dataset plans and half using generated plans with deviations from the supplied instructions. With room requirements specified, these starting plans can represent initial or intermediate stages of co-design. Each case tests one subsequent update.

We form partial briefs by randomly withholding requirements, retaining the footprint, units, allowed functions, visible counts, and at most one placement constraint. After fixing each starting plan, we select an edit addressing a withheld count or placement requirement that remains unmet, replacing a requirement, or changing a room's area by at least 20\% from its starting area. Repair rounds keep the same edit and resize targets. Corrections identify superseded requirements.

We deduplicate cases, check starting geometry and initial requirements, and review instruction feasibility. Each case stores the brief, starting plan, instruction, and private predicates for requested changes and retained requirements, including the footprint and entrances.

\textbf{Generation briefs.} Generation briefs follow the input conditions in Table~\ref{tab:generation}. Available attributes include RPLAN entrance coordinates and aspect ratios, and CubiCasa5K area shares, wall gaps, furniture sizes, and furniture-to-room membership. Target polygons and drawings remain private. The supplementary material details attribute disclosure and scale.

\subsubsection{Evaluation Metrics}

Table~\ref{tab:single-edit} reports failure rate, requested-edit satisfaction, requirement retention, acceptability, and usability; geometric validity contributes to acceptability (Section 5). Table~\ref{tab:multi-turn} tracks acceptability and usability across memory checkpoints. Table~\ref{tab:generation} reports IoU, connectivity GED~\cite{shabani2023housediffusion}, and FID~\cite{heusel2017fid}.

\subsubsection{Comparison Methods}

\textbf{For co-design.} DirectEdit receives the initial brief, starting plan, instruction, design rules, and fixed examples, and returns one revision. SelfRefine revises within a continuing context using rendered views and measurements under a matched budget. HistoryPlan, LedgerPlan, and CoPlan share the workflow but use chronological history, a running summary with an active-requirement ledger, or ASM, respectively.

\textbf{For generation.} DirectGen generates one layout from CoPlan's task description, brief, footprint, and rules. SelfRefine revises using fixed examples, rendered views, and spatial measurements. Table~\ref{tab:generation} includes CoPlan and published baselines with their native inputs and evaluation protocols.

\begin{table}[!t]
\centering
\caption{Cross-task learning on 20 fixed held-out tests per dataset, using memory from the remaining 180 IFCD cases at checkpoints 0, 60, 120, and 180. Zero tasks is the reference without cross-task experience. Scores are measured after the revision process for one user edit instruction and use a 0--1 scale.}
\label{tab:multi-turn}
\footnotesize
\setlength{\tabcolsep}{2.5pt}
\renewcommand{\arraystretch}{1.15}
\begin{tabular*}{\columnwidth}{@{\extracolsep{\fill}}llcccc@{}}
\toprule
 & & \multicolumn{4}{c}{Prior source tasks} \\
\cmidrule(lr){3-6}
Dataset & Metric & \shortstack{0\\(reference)} & 60 & 120 & 180 \\
\midrule
RPLAN & Acceptability $\uparrow$ & 0.856 & 0.873 & 0.877 & 0.882 \\
 & Usability $\uparrow$ & 0.820 & 0.849 & 0.864 & 0.873 \\
\midrule
CubiCasa5K & Acceptability $\uparrow$ & 0.825 & 0.832 & 0.856 & 0.861 \\
 & Usability $\uparrow$ & 0.739 & 0.761 & 0.775 & 0.773 \\
\bottomrule
\end{tabular*}\par
\end{table}

\begin{table*}[!t]
\centering
\caption{Floorplan generation comparisons grouped by dataset and input condition. Base provides the footprint, entrance, adjacency, and room inventory; Base + spatial details adds coarse room locations and room-size information. We report micro-averaged IoU where available and otherwise use the single IoU reported by the method. N/A denotes a score unavailable for this comparison.}
\label{tab:generation}

\scriptsize
\setlength{\tabcolsep}{3pt}
\begin{tabular}{p{0.08\textwidth}p{0.18\textwidth}p{0.17\textwidth}p{0.12\textwidth}p{0.055\textwidth}p{0.055\textwidth}}
\toprule
Dataset & Method & Input & IoU (\%) $\uparrow$ & GED $\downarrow$ & FID $\downarrow$ \\
\midrule
RPLAN & HouseDiffusion~\cite{shabani2023housediffusion} & Base & N/A & 2.50 & 9.50 \\
 & FMLM~\cite{shiohara2026fml} & Base & N/A & 1.24 & 14.2 \\
 & Graph2Plan~\cite{hu2020graph2plan} & Base + spatial details & 80.0 & 3.43 & 22.8 \\
 & Tell2Design~\cite{leng2023tell2design} & Base + spatial details & 54.3 & 6.94 & 30.5 \\
 & ChatHouseDiffusion~\cite{qin2024chathousediffusion} & Base + spatial details & 60.6 & 2.36 & 11.3 \\
 & CARD~\cite{zeng2025card} & Base + spatial details & 89.0 & N/A & 7.65 \\
 & DirectGen & Base + spatial details & 54.8 & 1.42 & 27.4 \\
 & SelfRefine & Base + spatial details & 57.0 & 1.28 & 25.9 \\
\addlinespace
 & \textbf{CoPlan} & \textbf{Base} & \textbf{78.7} & \textbf{0.81} & \textbf{13.2} \\
 & \textbf{CoPlan} & \textbf{Base + spatial details} & \textbf{89.6} & \textbf{0.73} & \textbf{7.19} \\
\midrule
CubiCasa5K & VectorFloorSeg~\cite{yang2023vectorfloorseg} & Base + spatial details & 62.5 & N/A & N/A \\
 & DirectGen & Base + spatial details & 52.9 & 1.62 & 33.1 \\
 & SelfRefine & Base + spatial details & 53.7 & 1.04 & 29.3 \\
\addlinespace
 & \textbf{CoPlan} & \textbf{Base + spatial details} & \textbf{76.2} & \textbf{0.85} & \textbf{13.7} \\
\bottomrule
\end{tabular}
\end{table*}

\subsection{Interactive Co-Design}

We test whether revisions satisfy new requests while preserving compatible earlier requirements. We evaluate one user edit on all 200 IFCD cases per dataset, with cross-task memory disabled and the initial-design context retained. All methods receive identical briefs, starting plans, and instructions, while evaluation annotations remain private.

All LLM components use OpenAI's GPT-6 Luna, with at most five revision rounds per instruction (one for DirectEdit). Task-local state resets between cases.

Relative to LedgerPlan, CoPlan improves requested-edit satisfaction by 0.123 on RPLAN and 0.142 on CubiCasa5K, and retention by 0.186 and 0.192, respectively (Table~\ref{tab:single-edit}). These gains support ASM's role in maintaining active requirements during revision.

\subsection{Learning from Experience Across Tasks}

This study tests whether experience improves later, independent designs. We split each dataset's 200 IFCD cases into 20 fixed held-out tests and 180 source tasks, disjoint by building and source. CoPlan processes source tasks sequentially and extracts lessons. Snapshots after 0, 60, 120, and 180 tasks are tested on the same 20 edits; zero tasks is the reference without cross-task experience.

Task-local state resets between source tasks, while reusable memory persists. Each test begins with independent task-local state and a fixed memory snapshot; test episodes are discarded without updating memory. We repeat memory collection using three orders of the same source tasks, keeping the test set fixed and counting every source-task attempt toward experience exposure.

Experience collected from earlier tasks improves acceptability and usability over the zero-task reference on both datasets (Table~\ref{tab:multi-turn}).

\subsection{Supporting Floorplan Generation Results}

To test the shared workflow on initial layout generation, we report CoPlan, LLM baseline, and published scores by dataset and input condition (Table~\ref{tab:generation}). CoPlan achieves higher IoU and lower GED and FID than the LLM baselines on both datasets. Published baseline scores provide context under their respective input conditions and evaluation protocols.

\subsection{Qualitative Results}

\begin{figure*}[t]
\centering
\includegraphics[width=\textwidth]{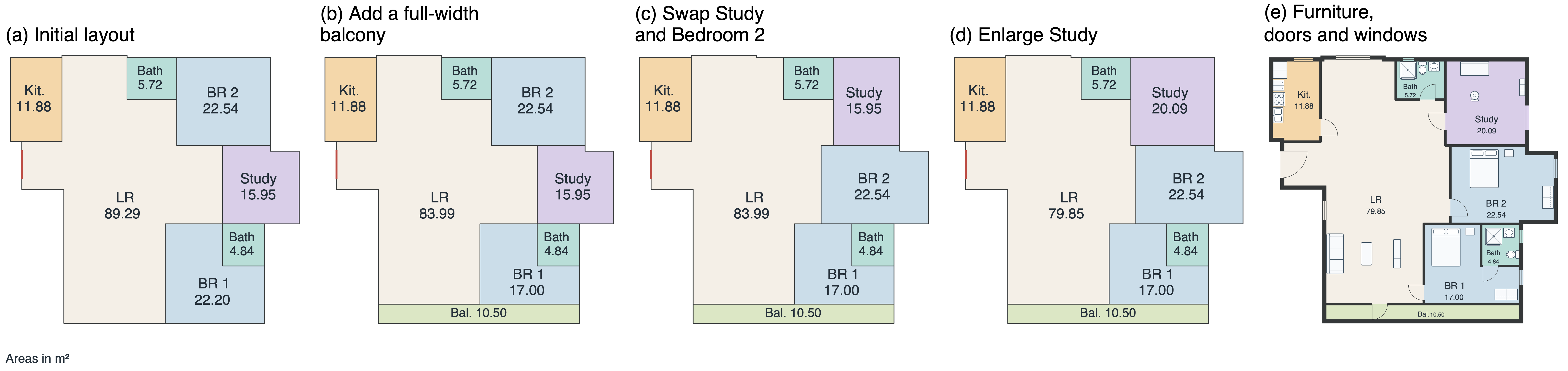}
\caption{Successive revisions in an interactive co-design session: (a) initial layout; (b) addition of a full-width balcony; (c) exchange of the study and Bedroom 2 locations; (d) enlargement of the study; and (e) final layout.}
\label{fig:qualitative-codesign}
\end{figure*}

\begin{figure*}[t]
\centering
\includegraphics[width=\textwidth]{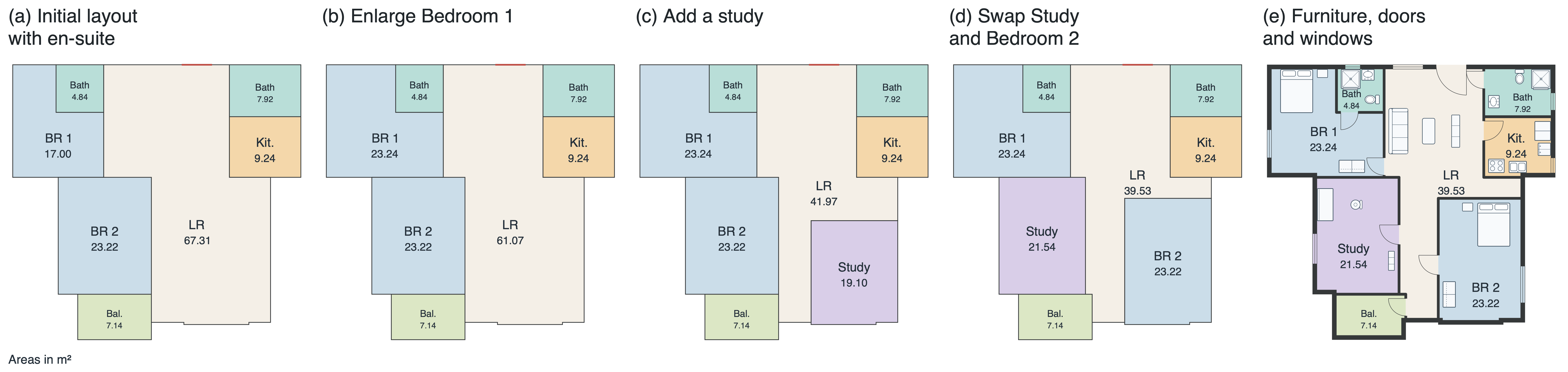}
\caption{Successive user-directed revisions: (a) initial layout with an en-suite bathroom; (b) enlargement of Bedroom 1; (c) addition of a study; (d) exchange of the study and Bedroom 2 locations, extending the study to the balcony; and (e) final layout with furniture, doors, and windows.}
\label{fig:qualitative-codesign-49266}
\end{figure*}

Figures~\ref{fig:qualitative-codesign} and~\ref{fig:qualitative-codesign-49266} illustrate revisions to room size, function, and placement under evolving requirements while preserving compatible earlier decisions.

\section{Ablation Studies and Evaluation Validation}
\label{sec:ablations}

\begin{table}[!t]
\centering
\caption{Representation ablation on 50 paired resizing/relocation cases per dataset, with memory disabled. List: adjacency list; Obj.: object-associated relations. Accept.: acceptability. Scores use a 0-1 scale; failed cases contribute zero.}
\label{tab:representation}
\footnotesize
\setlength{\tabcolsep}{2.5pt}
\begin{tabular*}{\columnwidth}{@{\extracolsep{\fill}}llcc@{}}
\toprule
Dataset & Representation & Retention $\uparrow$ & Accept. $\uparrow$ \\
\midrule
RPLAN & List & 0.659 & 0.716 \\
 & Obj. & 0.809 & 0.845 \\
\midrule
CubiCasa5K & List & 0.626 & 0.690 \\
 & Obj. & 0.802 & 0.820 \\
\bottomrule
\end{tabular*}
\end{table}

\begin{table}[!t]
\centering
\caption{Spatial defects versus valid redesigns. Rows score original and modified plans. Geom.: geometric validity; Usab.: usability (both 0--1); external LLM judge: 0--10.}
\label{tab:evaluation-validation}
\footnotesize
\setlength{\tabcolsep}{2.5pt}
\begin{tabular*}{\columnwidth}{@{\extracolsep{\fill}}lccccc@{}}
\toprule
Pair group & IoU (\%) $\uparrow$ & GED $\downarrow$ & LLM $\uparrow$ & Geom. $\uparrow$ & Usab. $\uparrow$ \\
\midrule
Original reference & 100 & 0 & 8.7 & 1 & 0.89 \\
Geometry & 90.3 & 1.56 & 6.8 & 0.41 & 0.71 \\
Access/privacy & 74.2 & 2.75 & 7.1 & 0.89 & 0.60 \\
Valid redesigns & 40.3 & 3.87 & 8.3 & 0.92 & 0.87 \\
\bottomrule
\end{tabular*}\par
\end{table}

\subsection{Spatial Representation}

We test whether placing relations alongside their objects improves revision by comparing adjacency lists and object-associated relations on 50 held-out cases per dataset, balanced between resizing and relocation. Both representations retain identifiers, types, functions, geometry, required host and connection references, instructions, and rendered views; only the organization of relational content differs.

With memory disabled, we fix reference examples and match revision budgets, applying each representation consistently across prompts, outputs, and tools. Object-associated relations improve retention and acceptability over adjacency lists (Table~\ref{tab:representation}), supporting relational context alongside spatial objects.

\subsection{Memory Component Ablation}

We assess ASM during single-edit revision and cross-task learning. For single edits, we compare retention and acceptability after replacing ASM with chronological history or a running summary and requirement ledger, with explicit instructions and workflow fixed (Table~\ref{tab:single-edit}). For cross-task learning, we assess conditional lessons through acceptability and usability against a zero-task reference that retains task-local reconciliation without cross-task experience (Table~\ref{tab:multi-turn}).

\subsection{Validation of the Evaluation Framework}

We test whether validity and usability distinguish spatial defects from valid redesigns using 30 reviewed layout pairs: 10 each for geometric defects, access/privacy defects, and valid redesigns under the same brief. Defects include overlap, boundary excursions, disconnection, and private-room transit; valid redesigns preserve requirements.

We verify changes through spatial measurements and manual inspection using fixed passage policies, thresholds, access conditions, and renderings with consistent margins. We distinguish door-supported connectivity from inferred adjacency. An LLM judge scores quality from 0 to 10.

Geometric defects reduce geometric validity, while access/privacy defects reduce usability (Table~\ref{tab:evaluation-validation}). Valid redesigns retain high validity and usability despite lower original-to-modified IoU and higher door-graph GED, supporting evaluation beyond reference similarity.

\section{Conclusion}
\label{sec:conclusion}

CoPlan integrates spatial reasoning and adaptive memory for training-free floorplan generation and interactive co-design. GSFR connects design intentions to geometry and localized feedback; ASM reconciles requirements and learns conditional lessons while prioritizing explicit instructions. IFCD and the reference-free evaluation framework assess requirement satisfaction, geometric validity, and functional usability. The results support structured requirement tracking during revision and experience reuse across tasks, while diagnostic comparisons show that valid redesigns can differ substantially from their references.

{
    \small
    \bibliographystyle{ieeenat_fullname}
    \bibliography{main}
}

\end{document}


\onecolumn
\maketitle
\renewcommand{\thesection}{\Alph{section}}
\counterwithin{table}{section}
\noindent This supplement first illustrates presentation views of generated floorplans and presents the five-instruction co-design experiment, then expands the representation, memory, and evaluation definitions in main-text Sections 3--5 and clarifies the protocols in Sections 6--7. References to numbered main-text tables use the main paper's numbering.

\section{From Floorplan JSON to Presentation Views}
\label{supp:presentation}

The shared floorplan representation supports multiple presentation views while preserving footprint and room geometry. Figure~\ref{fig:supp-rendering-triplets} shows three examples, each as a segmentation-style line drawing, an architectural drawing with wall thickness and furniture icons, and a shaded 3D illustration.

\begin{center}
\begin{minipage}{\textwidth}
\captionsetup{hypcap=false}
\centering
\setlength{\tabcolsep}{3pt}
\begin{tabular}{@{}ccc@{}}
\small Segmentation-style lines & \small Wall thickness and icons & \small 3D illustration \\[3pt]
\multicolumn{3}{@{}l}{\small\textbf{(a) Example 1}} \\[2pt]
\includegraphics[width=.31\textwidth,height=.145\textheight,keepaspectratio]{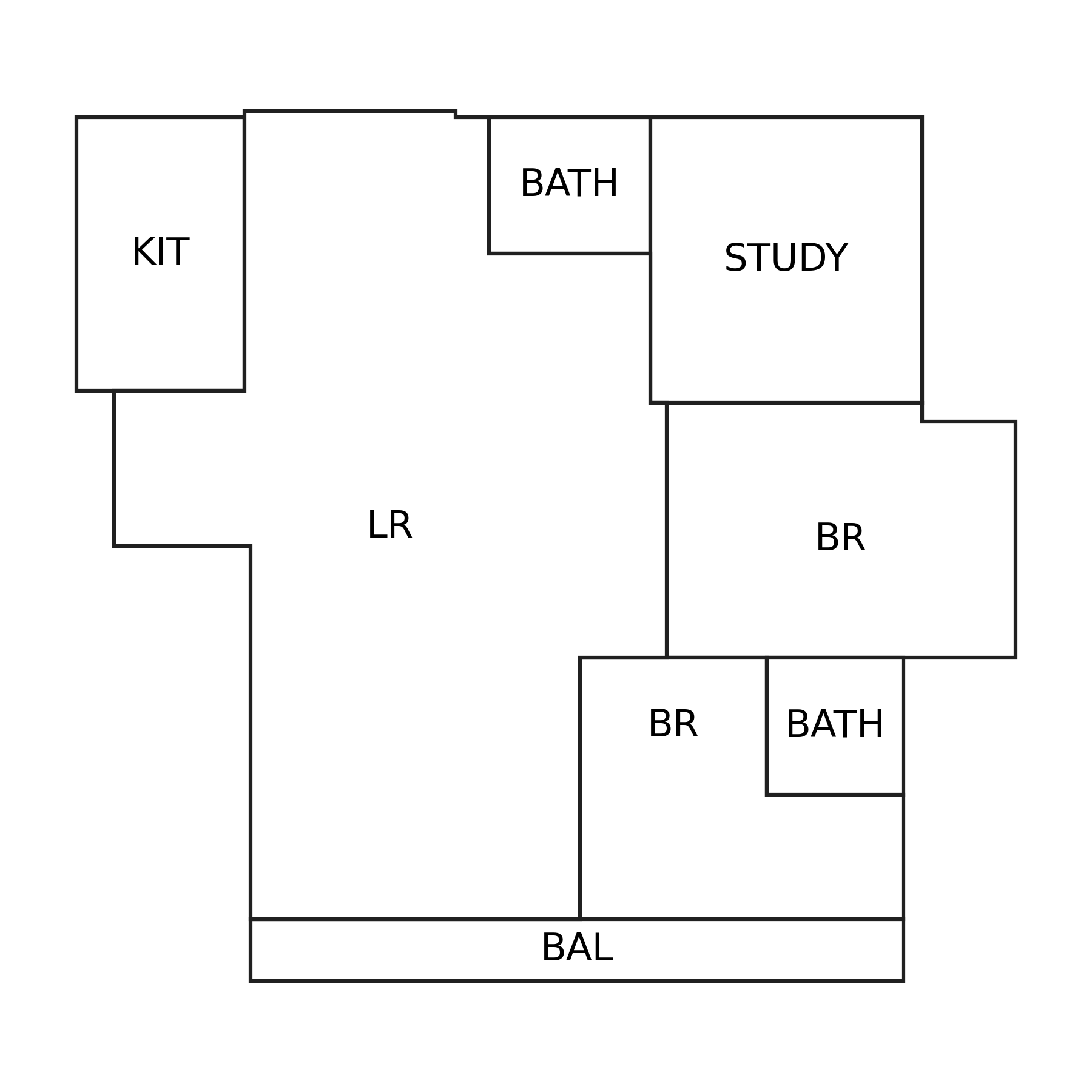} &
\includegraphics[width=.31\textwidth,height=.145\textheight,keepaspectratio]{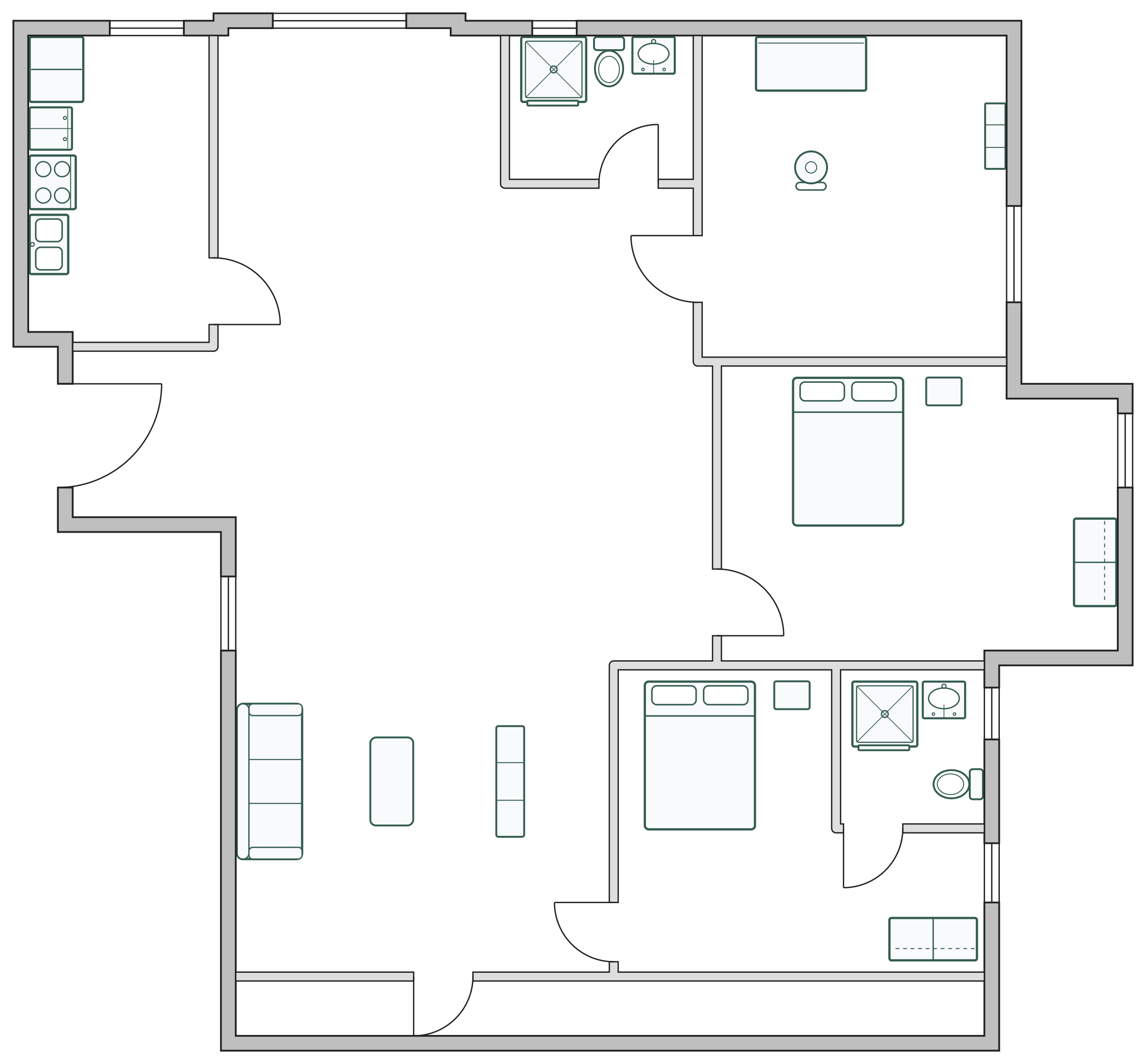} &
\includegraphics[width=.31\textwidth,height=.145\textheight,keepaspectratio]{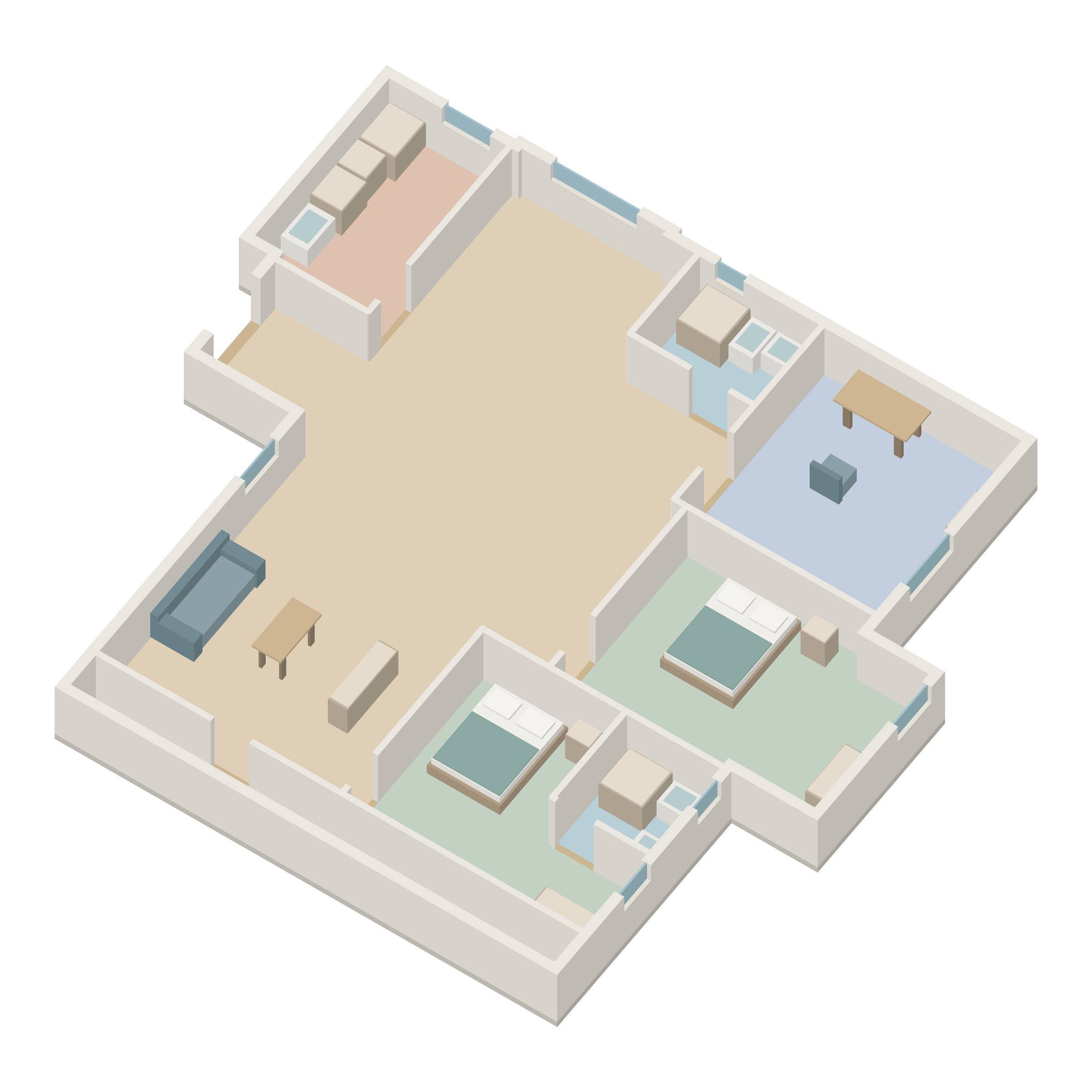} \\[5pt]
\multicolumn{3}{@{}l}{\small\textbf{(b) Example 2}} \\[2pt]
\includegraphics[width=.31\textwidth,height=.145\textheight,keepaspectratio]{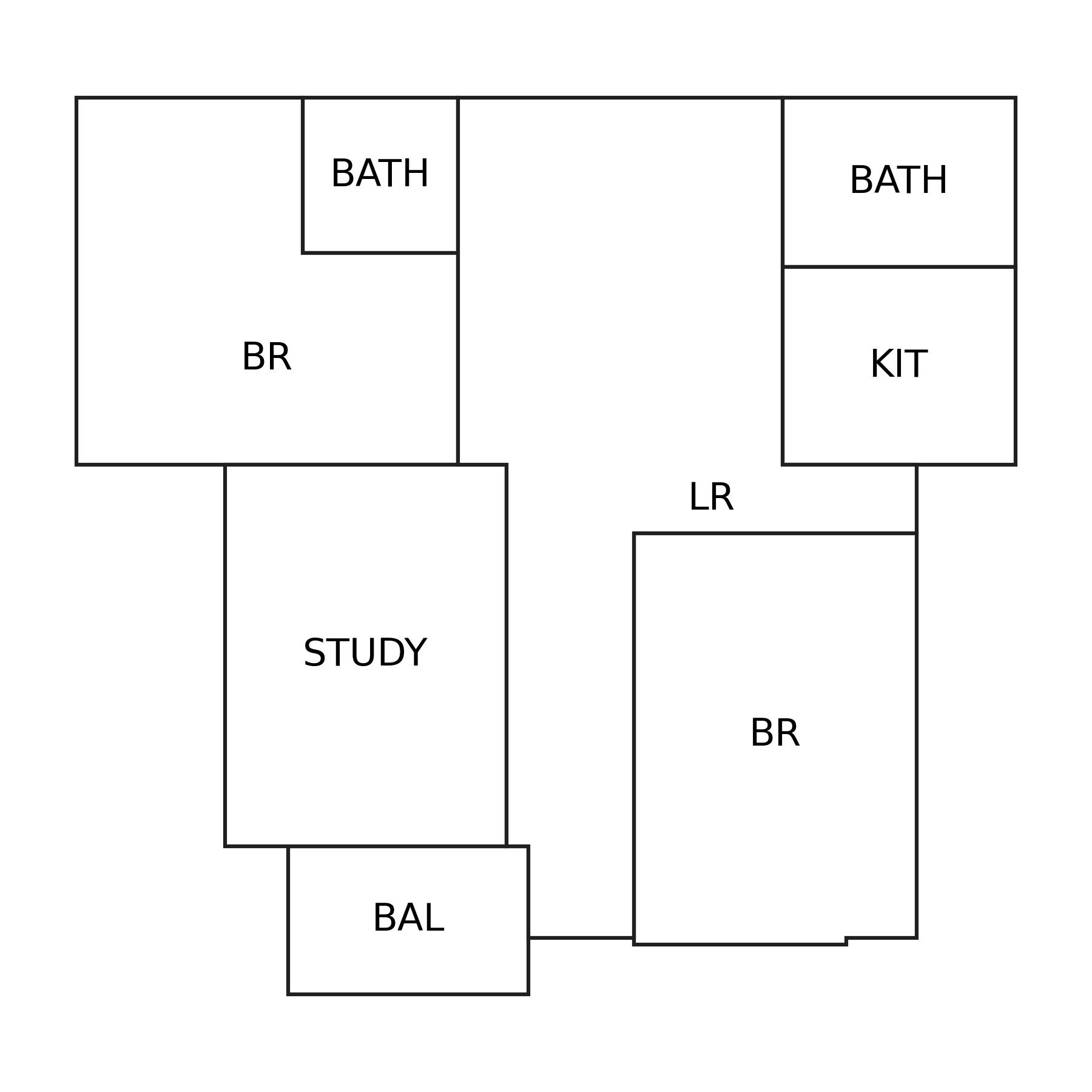} &
\includegraphics[width=.31\textwidth,height=.145\textheight,keepaspectratio]{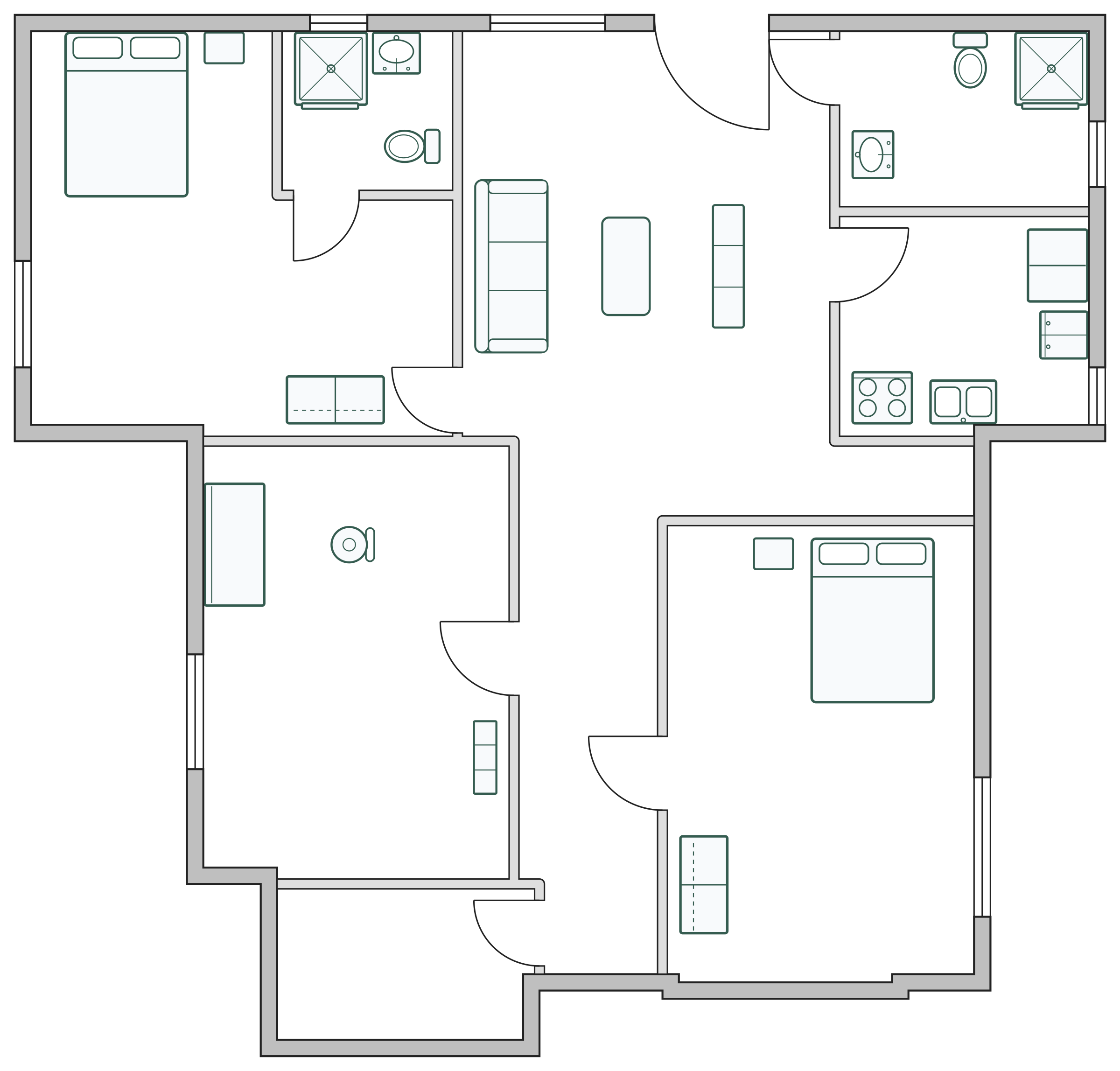} &
\includegraphics[width=.31\textwidth,height=.145\textheight,keepaspectratio]{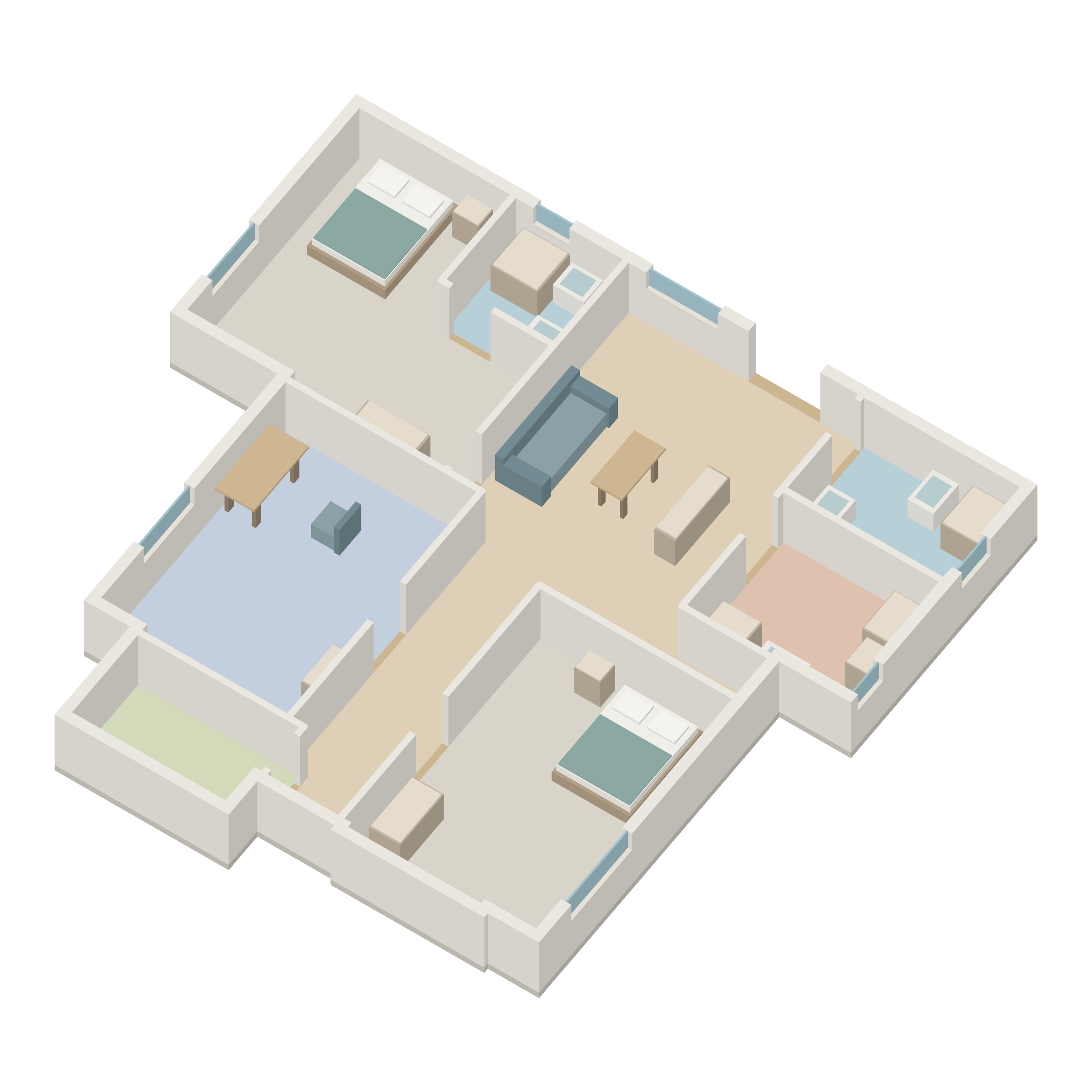} \\[5pt]
\multicolumn{3}{@{}l}{\small\textbf{(c) Example 3}} \\[2pt]
\includegraphics[width=.31\textwidth,height=.145\textheight,keepaspectratio]{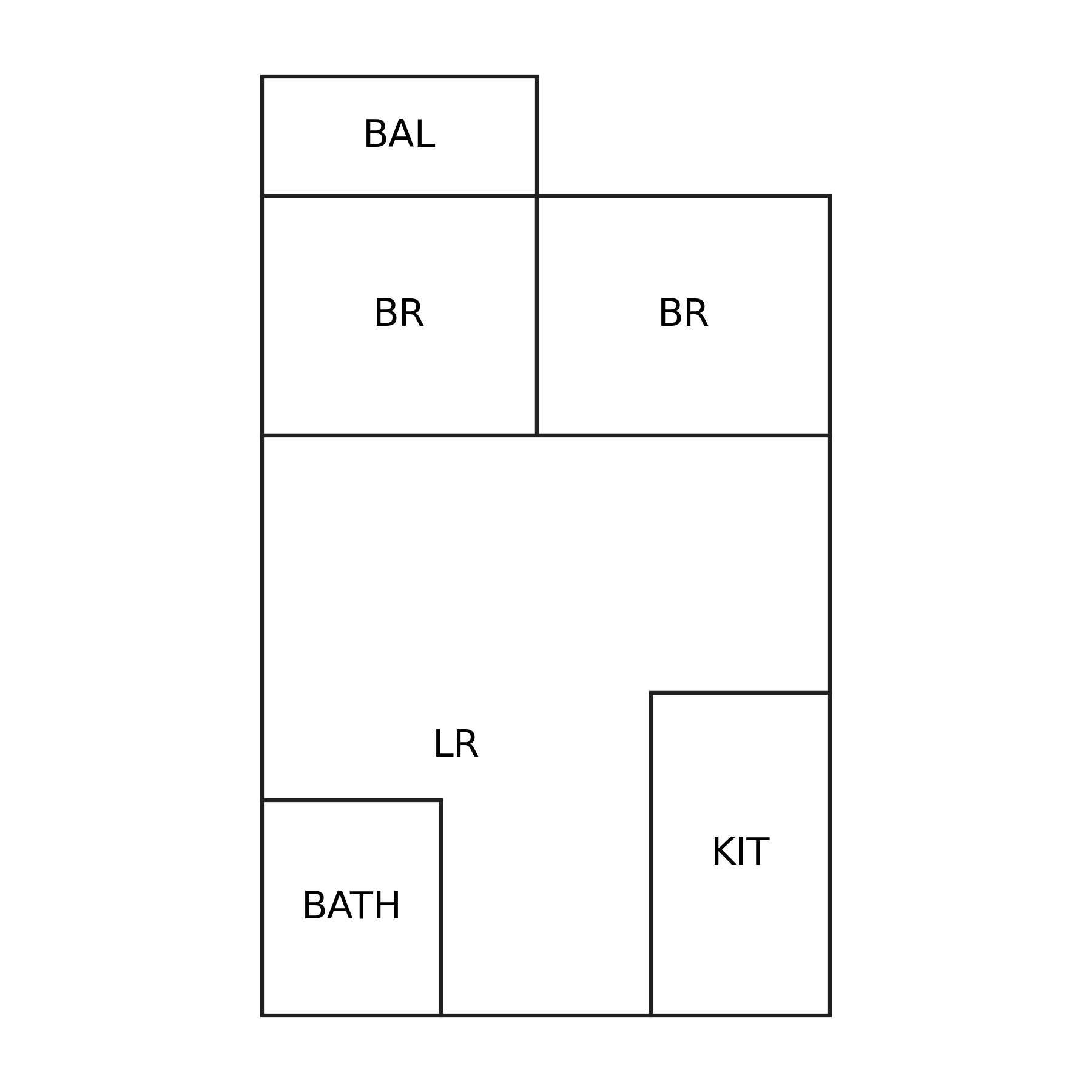} &
\includegraphics[width=.31\textwidth,height=.145\textheight,keepaspectratio]{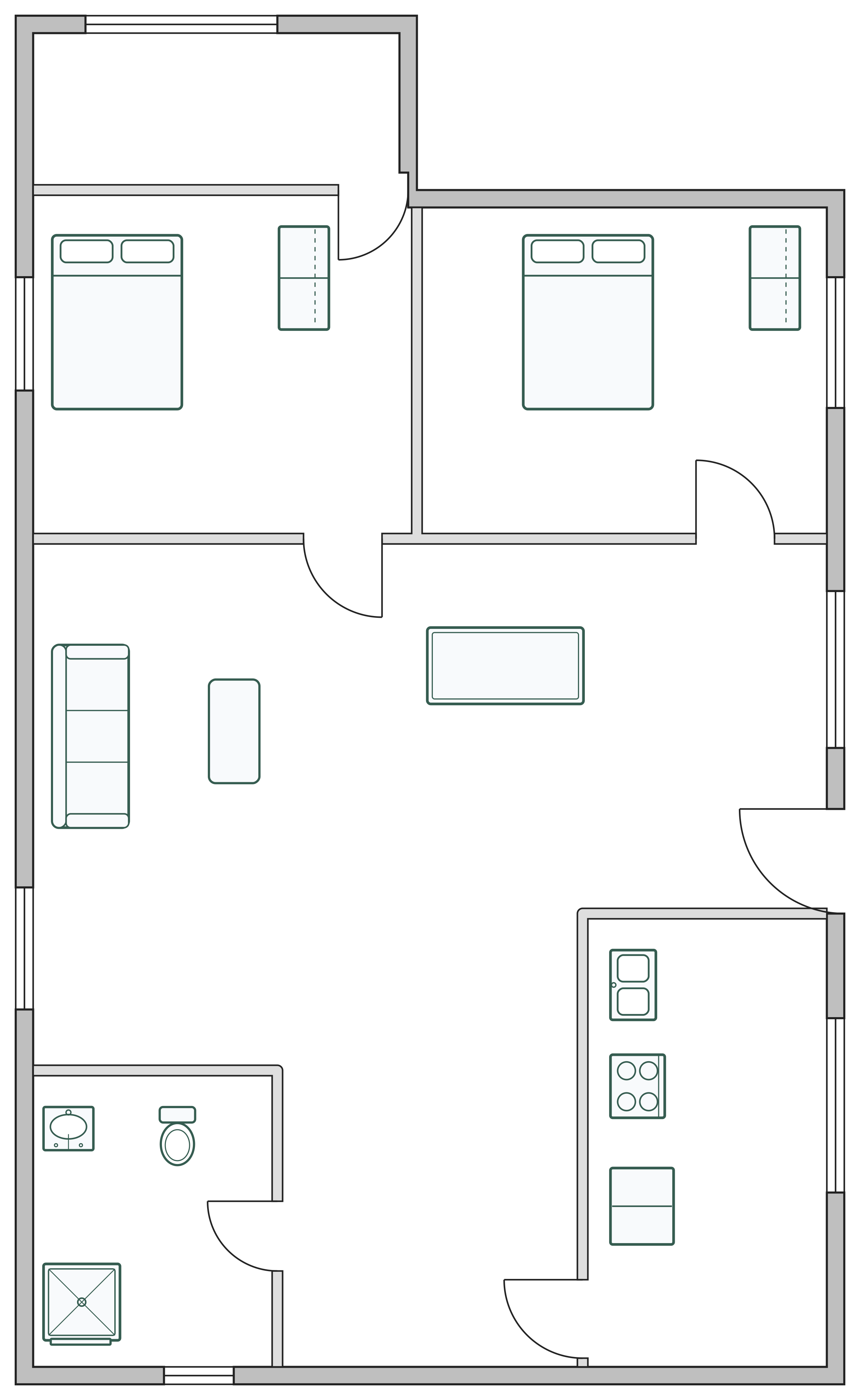} &
\includegraphics[width=.31\textwidth,height=.145\textheight,keepaspectratio]{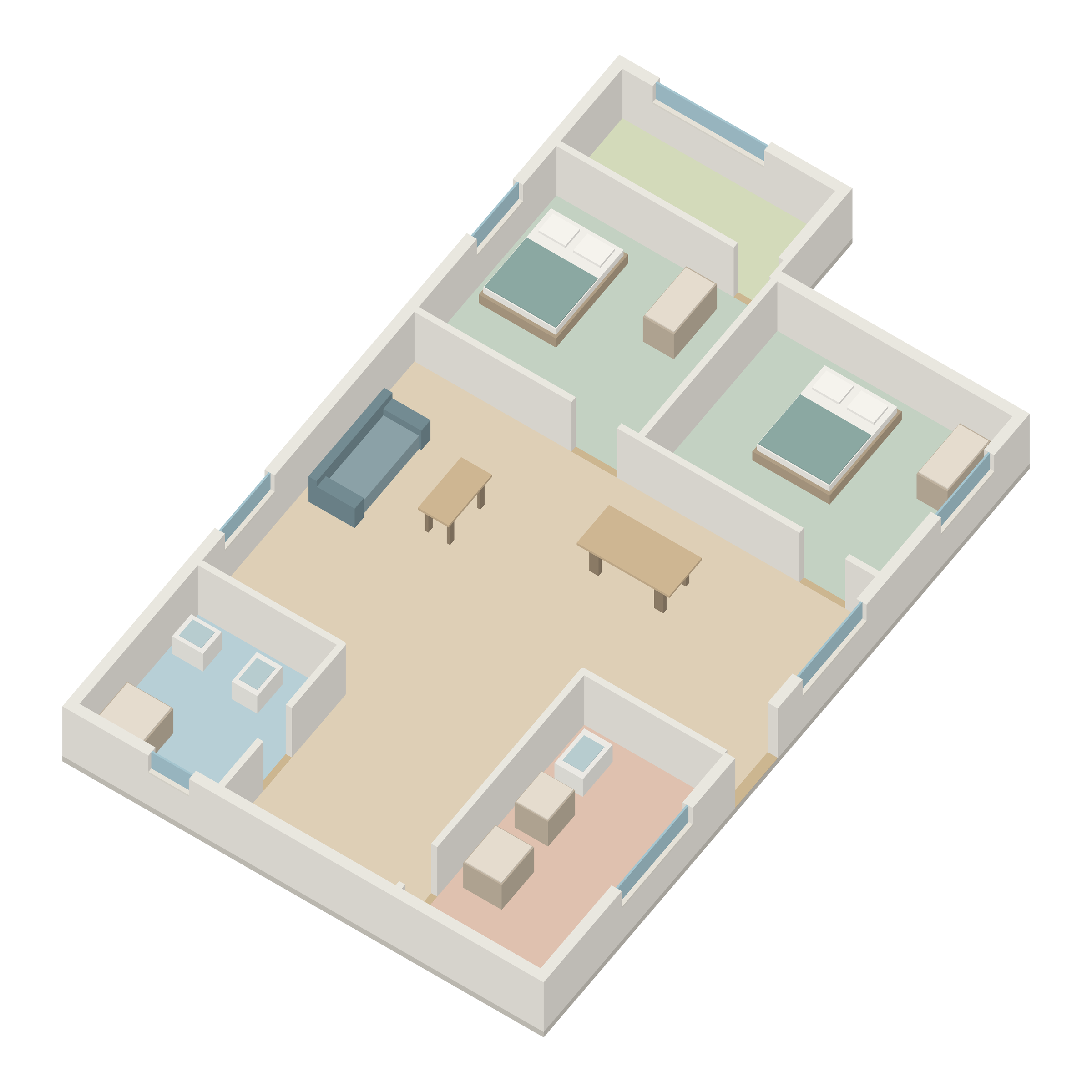}
\end{tabular}
\captionof{figure}{Three presentation views of each floorplan. Left: room boundaries and function labels. Middle: architectural line drawings with wall thickness, opening symbols, and furniture icons. Right: shaded 3D illustrations from the same JSON, with lowered walls to expose the interior. Furniture, added openings, and vertical dimensions are presentation settings; the footprint and room geometry remain unchanged across each row.}
\label{fig:supp-rendering-triplets}
\end{minipage}
\end{center}

\twocolumn

\section{CoPlan Across Five Successive Instructions}
\label{supp:multiturn}

\begin{table*}[t]
\centering
\caption{CoPlan across five successive instructions on RPLAN and CubiCasa5K sessions, with cross-task memory disabled. Req. met: requested-edit satisfaction; Prev. req. kept: retention of compatible earlier requirements.}
\label{tab:supp-multiturn-performance}
\scriptsize
\setlength{\tabcolsep}{4pt}
\begin{tabular*}{\textwidth}{@{\extracolsep{\fill}}llccccccc@{}}
\toprule
Dataset & Method & Turn & Failure $\downarrow$ & Geom. validity $\uparrow$ & Req. met $\uparrow$ & Prev. req. kept $\uparrow$ & Acceptability $\uparrow$ & Usability $\uparrow$ \\
\midrule
RPLAN & CoPlan & 1 & 0.02 & 0.849 & 0.976 & 0.972 & 0.912 & 0.824 \\
 &  & 2 & 0.04 & 0.847 & 0.896 & 0.943 & 0.883 & 0.821 \\
 &  & 3 & 0.04 & 0.850 & 0.887 & 0.883 & 0.868 & 0.821 \\
 &  & 4 & 0.08 & 0.827 & 0.847 & 0.824 & 0.831 & 0.818 \\
 &  & 5 & 0.10 & 0.823 & 0.838 & 0.812 & 0.824 & 0.818 \\
\midrule
CubiCasa5K & CoPlan & 1 & 0.06 & 0.855 & 0.939 & 0.857 & 0.877 & 0.821 \\
 &  & 2 & 0.08 & 0.848 & 0.896 & 0.823 & 0.854 & 0.826 \\
 &  & 3 & 0.10 & 0.837 & 0.847 & 0.787 & 0.827 & 0.738 \\
 &  & 4 & 0.12 & 0.824 & 0.815 & 0.757 & 0.805 & 0.807 \\
 &  & 5 & 0.16 & 0.793 & 0.772 & 0.730 & 0.772 & 0.768 \\
\bottomrule
\end{tabular*}
\end{table*}

This experiment evaluates requirement retention and correction handling across a continuing co-design session. We select 100 dataset-derived starting plans, 50 each from RPLAN and CubiCasa5K, and apply five successive user instructions to each plan. Starting geometry and initial requirements are checked before selection; source, building, and layout identities are deduplicated, and reference examples exclude the selected evaluation layouts. CoPlan retains its current plan and task-local ASM state throughout each session, with cross-task memory disabled.

\textbf{Adaptive instructions.} Before each user turn, a separate GPT-6 Luna instruction generator inspects the current plan, initial brief, instruction history, and active requirements. The five turns follow the sequence: new information, relative resizing, explicit correction, relative resizing, and new information. In this experiment, new information specifies an omitted, unmet room count or placement. Placement uses the centroid of the sole room of a function with an active count of one. The correction replaces an earlier count or placement requirement. Each resize changes a selected room's area by at least 20\%, preserving its identifier and function. Its absolute target is measured from the plan immediately before that instruction and remains fixed throughout repair. An earlier area requirement for the same room is explicitly replaced.

The generator selects the operation and target and supplies a feasibility rationale; deterministic wording binds the issued instruction to its evaluation predicate. Checks enforce the request category, a nontrivial target, explicit supersession, and consistency with retained requirements. Preparation reserves two unspecified count or singleton-placement requirements, retaining one for the final turn. Invalid proposals receive up to three attempts. Feasibility assessment combines the LLM rationale with these checks. The footprint, entrance geometry, and compatible earlier requirements remain active.

\textbf{Execution and reporting.} CoPlan uses at most five revision rounds per instruction, with a session budget of 150 design calls and four million tokens. A turn with terminal output failure receives zero scores; the last available plan is retained as the starting state for the next instruction. The instruction sequences are adapted to CoPlan's outputs. Each instruction, its fixed target, the returned plans, and task-local memory records are saved for replay.

Table~\ref{tab:supp-multiturn-performance} reports performance after each instruction. Usability follows the fixed-category policy.

\section{Spatial Representation and Revision State}
\label{supp:representation}

\subsection{Task Inputs and Requirement Semantics}

The initial brief may specify only part of the design. Unspecified design attributes remain open for design; explicit requirements constrain the relevant choices. For example, a complete room inventory fixes the stated functions and counts. Co-design adds a starting plan and interaction history to this brief. History retains the sequence and provenance of user decisions, while \(C_t\) identifies the requirements that currently govern revision. Observed features of a generated plan and suggestions from reference layouts have advisory status until adopted by the user.

Information omission in partial briefs follows a hierarchy: building footprint, room identity and function label, then room attributes. The footprint is always provided. A room can be omitted together with its associated attributes, or an attribute such as size can be withheld while retaining the room's identity and function label. Size and aspect-ratio constraints are therefore supplied only for labeled rooms; an unlabeled room is never described solely by an area and aspect ratio.

The update in main-text Section 3 operates on individual requirements. An addition has \(\Delta_t^-=\varnothing\); a cancellation can remove a requirement without supplying a replacement; a correction removes the superseded condition and adds the new one. Withdrawing a requirement releases its constraint on the design; removing a spatial instance is a geometric change governed by the updated requirements. A later instruction changes only the requirements it supersedes. Compatible earlier requirements remain active, even when satisfying them requires changing other parts of the geometry. An unresolved conflict prompts clarification while preserving the current candidate and the conflicting evidence.

The semantic requirement set \(C_t\) and the evaluation predicates have different roles. The agents interpret the supplied brief and active requirements. The evaluator translates annotated, measurable requirements into the binary checks used in main-text Section 5.3. Different floorplans can pass the same checks. Graded acceptability measures partial satisfaction and geometric quality.

\subsection{From GSFR Components to Spatial Records}

The four GSFR components organize information used throughout revision. A floorplan stores its units, footprint polygon (the field \texttt{bounding\_box}), and a list of elements. Each element has a persistent \texttt{id}, a \texttt{type}, reconstructable \texttt{geometry}, and \texttt{semantics}. Room rectangles use \texttt{bbox} coordinates \([x_{\min},y_{\min},x_{\max},y_{\max}]\); polygons use ordered vertices, and composite shapes use unions of primitives. Doors and openings use line segments with host and connection references. All coordinates within a plan share its declared units.

Instance geometry supplies \(\mathcal V_k\). Fields such as adjacency, relative direction, containment, and door connections supply \(\mathcal R_k\). Functions and intended placements, together with active requirements and decisions to preserve or change, supply \(\mathcal I_k\). Validation messages identify affected instances through the same identifiers and supply \(\mathcal D_k\). The two excerpts in main-text Section 4.1 illustrate selected fields from separate records; the balcony feedback refers to the balcony identifier.

For example, enlarging a bedroom changes its polygon and can displace a door on the moved partition. The bedroom identifier links the requested change to its geometry and relations; the door's host and connection references identify the associated opening. Validation can then localize a boundary-support error to that door, allowing the next revision to coordinate the partition and opening while retaining an unrelated kitchen-location requirement. Geometry and semantic declarations are checked together.

\subsection{User Turns, Candidate Revisions, and Tasks}

As in the main text, \(B\) denotes the footprint and \(\mathcal Z_k\) the current GSFR state. A user turn \(t\) introduces an instruction and an updated active requirement set \(C_t\). The revision index \(k\) counts proposals within the workflow: several candidate revisions can share the same \(t\). Feedback-driven repair preserves the active requirements and the interpretation of the current instruction across candidate revisions. Generation begins from a brief and footprint; co-design begins from the retained plan and reconciled requirements.

A task comprises the initial design context and its user-directed revisions. Task-local requirements and episodes persist through its repair rounds. Across independent tasks, task-local state resets and approved reusable lessons can persist. Lesson review uses five completed independent tasks. The IFCD experiment measures one update from each supplied starting state. Section~\ref{supp:multiturn} specifies a complementary protocol for five successive instructions within a session, and the main-text qualitative figures illustrate successive design revisions.

\subsection{Agent Responsibilities and Feedback Provenance}

Each Planner proposal is a complete floorplan, including retained elements. The Refiner performs representation cleanup and safe local repairs: it preserves room identities, the requested program, the perimeter, and intended relationships. It checks complete affected polygons and attached openings together. A proposed local repair is discarded if it creates a new overlap, boundary excursion, invalid polygon, or hard-requirement violation. Corrected local defects are recorded as warnings; unresolved geometric or requirement conflicts are returned as errors for the Planner to address through a new design proposal.

Measurements and feedback refer to the candidate that produced them. The Planner rechecks historical Validator findings against the current geometry, while Refiner errors describe the latest refinement attempt. A new user instruction advances the instruction version and requires validation under the updated requirements before acceptance.

\subsection{Measurement Inputs and Stopping Conditions}

Let \(\mathbf m_k\) and \(\mathbf v_k\) denote measurements and rendered views of the refined state \(\overline{\mathcal Z}_k\), and \(\overline{\mathcal V}_k\), \(\overline{\mathcal R}_k\), and \(\overline{\mathcal I}_k\) its instances, relations, and intentions. The \(\operatorname{Validator}\) checks requirements, geometric validity, and clear usability problems without editing geometry. Its feedback \(\mathcal D_k^{\mathrm{val}}\) enters the next state:
\[
\begin{aligned}
\mathcal D_k^{\mathrm{val}}
 &=\operatorname{Validator}(\overline{\mathcal Z}_k;C_t,\mathbf m_k,\mathbf v_k),\\
\mathcal Z_{k+1}
 &=(\overline{\mathcal V}_k,\overline{\mathcal R}_k,
\overline{\mathcal I}_k,\mathcal D_k^{\mathrm{val}}).
\end{aligned}
\]

Deterministic tools provide room areas and aspect ratios, room adjacency, and door connections. The Validator receives these measurements with the candidate layout, active requirements, confirmed user decisions, and rendered views. Applicable deterministic requirement checks supplement the LLM assessment. Localized feedback and any refinement or execution errors guide the next planning step. Private benchmark predicates, target layouts, and experimental scores remain outside the revision loop.

When a user amends the brief, ASM reconciles the requirements and CoPlan revises the retained candidate. The Planner can retrieve evidence, request clarification, draft a revision, accept the candidate, or stop. Clarification preserves the current candidate. Acceptance requires validation for the current instruction version, with no blocking validation, refinement, or execution errors and no pending review. Budget exhaustion is recorded separately from acceptance and experimental success. Evaluation uses the final returned candidate.

\section{Adaptive Spatial Memory: Formal Mechanisms}
\label{supp:memory}

Section 4.3 introduces the motivation and behavior of ASM. This section specifies requirement admission, lesson review, and corpus queries. As in the main text, \(t\) indexes user instructions, \(k\) candidate revisions, \(C_t\) active requirements, \(H_t\) interaction history, \(B\) the footprint, and \(\mathcal Z_k\) the GSFR design state. \(M_k\) is the memory context supplied to the Planner.

ASM combines requirement reconciliation, evidence-backed learning, and reference retrieval. Requirements specify what the current design must satisfy. Episodes record individual revisions and their feedback; lessons are design rules extracted from these records; references are existing layouts that inform unspecified design choices. ASM's immutable ledger records task, instruction-version, and source identifiers. Let \(\mathcal X_t\) denote conflicts, \(\mathcal U_t\) preferences, \(\mathcal L^{(j)}\) episodes and derived records after update \(j\), and \(\mathcal B\) the reference corpus. The memory state is \(\mathcal M=((C_t,\mathcal X_t,\mathcal U_t),\mathcal L^{(j)},\mathcal B)\).

\subsection{Requirement Admission and Context Assembly}

\textbf{Requirement reconciliation.} ASM adds, revises, or withdraws requirements while preserving compatible earlier constraints. Given instruction \(u_t\), the Memory Manager marks each previous requirement \(c\) for preservation, modification, cancellation, or clarification (\(\mathrm K,\mathrm M,\mathrm C,\mathrm U\)); \(\mathcal S_t\) identifies proposed changes to existing requirements:

\[
\begin{aligned}
m_t(c)&=\operatorname{MemoryManager}_{\mathrm{mark}}(c;C_{t-1},u_t,H_t),\\
\mathcal S_t&=\{c\in C_{t-1}:m_t(c)\in\{\mathrm M,\mathrm C\}\}.
\end{aligned}
\]

Requirements awaiting clarification remain unresolved. For a replacement \(d\), valid source citations \(c_d\), exact instruction quotations \(q_d\), and instruction versions \(\tau\) determine admission \(\chi_d\), where \(\mathbf1\) is an indicator:

\[
\chi_d=\mathbf 1\!\left[
 c_d\land q_d\land\tau_{\mathrm{old}}<\tau_{\mathrm{new}}=t
\right].
\]

The Memory Manager interprets requirement semantics, while the admission filter checks provenance and chronology. Admission decisions \(\chi\) determine which replacements are permitted in \((C_t,\mathcal X_t)=\operatorname{MemoryManager}_{\mathrm{reconcile}}(C_{t-1},u_t,H_t;\chi)\), preserving compatible constraints and raw events. Workflow rules take precedence over user requirements, which in turn take precedence over advisory knowledge. Preferences and conflicts remain task-local.

Context \(M_k=\operatorname{MemoryManager}_{\mathrm{context}}(C_t,\mathcal X_t,\mathcal K_k,\mathcal E_k)\) separates requirements, conflicts, applicable approved rules \(\mathcal K_k\), and selected episodes \(\mathcal E_k\). User updates enter immediately, while outdated advice awaits reconciliation.

\textbf{Selecting context.} Recall filters records by task scope, corpus, representation, units, applicability, and source exclusions. Lessons' cited evidence must remain eligible. The current plan supplies observed counts and dimensions for applicability matching.

Raw user instructions and unresolved conflicts take priority over advisory evidence. Eligible advisory records are ranked by query-term overlap, then importance and recency. References are ranked by available room-count and dimension similarity, with textual relevance and recency breaking ties. Advisory evidence is selected within the remaining context budget. Oversized references may retain only their source identifiers and summary; if these still exceed the budget, the reference is omitted. Mandatory evidence is preserved and any remaining overflow is recorded. Historical artifacts retain their instruction version and validation status, including failure or validation under an earlier brief.

\textbf{Illustrative correction.} Suppose an earlier instruction places the kitchen on the east and preserves the entrance. A later instruction, ``Move the kitchen to the west,'' proposes replacing only the kitchen-placement requirement. Its source quotation and newer instruction version justify supersession; entrance preservation remains active. If a new request leaves it unclear which requirement should change, the conflicting alternatives remain available for clarification.

\subsection{Lesson Extraction and Review}

\textbf{Evidence-backed learning.} ASM stores revision evidence in episodes \(e_k=(C_{t(k)},F_k,\mathcal D_k^{\mathrm{val}},\omega_k)\), retaining the candidate layout \(F_k\), validation feedback, refinement and execution errors \(\omega_k\), and instruction versions. An asynchronous Memory Manager LLM~\cite{zhao2024expel,xu2025amem} extracts lessons from episodes \(\mathcal E_{\leq j}\): \(\mathcal L^{(j+1)}=\operatorname{MemoryManager}_{\mathrm{extract}}(\mathcal L^{(j)},\mathcal E_{\leq j};\eta)\), with deterministic structure, provenance, scope, and duplicate checks \(\eta\). Each rule records its condition, action, reason, confidence, and supporting experience. Unsupported lessons, task restatements, and rules that conflict with instruction priorities are rejected. Rules and assessments are stored outside system prompts.

We review candidate rules once five distinct tasks that began after rule extraction have completed. Eligible evidence \(\mathcal E_{\ell,\mathrm{post}}^{\leq j}\) matches corpus, representation, and units. For rule \(\ell\), the LLM records its assessment of applicability, counterexamples, and task specificity in \(\mathbf a_\ell\); a deterministic operator updates status \(\sigma_\ell\):

\[
\begin{aligned}
\mathbf a_\ell^{(j+1)}
 &=\operatorname{MemoryManager}_{\mathrm{assess}}
 (\ell,\mathcal E_{\ell,\mathrm{post}}^{\leq j}),\\
\sigma_\ell^{(j+1)}
 &=\operatorname{MemoryManager}_{\mathrm{status}}
 (\sigma_\ell^{(j)},\mathbf a_\ell^{(j+1)}).
\end{aligned}
\]

Rules are approved when they apply across tasks with few counterexamples and rejected when evidence indicates poor applicability or excessive task specificity. Rules with mixed evidence remain candidates. Reviews recur over successive five-task windows. From snapshot \(j_k\), fixed at task start, the Planner receives only approved rules whose applicability indicator \(\alpha_k(\ell)=1\):

\[
\mathcal K_k=\{\ell\in\mathcal L_{\mathrm{approved}}^{(j_k)}:
\alpha_k(\ell)=1\}.
\]

Review evidence includes subsequent revision outcomes and counterexamples, with citations to the supplied tasks.

\subsection{Corpus Questions and Measurement}

\textbf{Reference retrieval.} To inform unspecified choices, the Planner retrieves layouts \(\mathcal P_k\) by room inventory and spatial similarity:

\[
\mathcal P_k=\operatorname{Planner}_{\mathrm{retrieve}}(B,C_t,\mathcal Z_k;\mathcal B).
\]

To clarify unspecified attributes \(\mathcal J_k\), such as bedroom-area ranges, the Planner formulates up to three corpus questions \(Q_k\):

\[
Q_k=\operatorname{Planner}_{\mathrm{query}}(\mathcal J_k;B,C_t,\mathcal Z_k),
\qquad 0\leq |Q_k|\leq 3.
\]

The question budget is shared across the entire task. If \(\mathcal K_{\mathrm{task}}\) indexes its query actions, then
\[
 \sum_{k\in\mathcal K_{\mathrm{task}}}|Q_k|\leq 3.
\]
This budget concerns corpus measurement questions; retrieving example plans and asking the user for clarification are separate actions.

The Memory Manager generates measurement code \(\mu_{Q_k}\) for corpus counts and geometric distributions, then summarizes answers \(A_k=\operatorname{MemoryManager}_{\mathrm{answer}}(Q_k,\mu_{Q_k}(\mathcal B))\). The answers report corpus coverage and inform unspecified design choices, while explicit requirements remain authoritative.

\textbf{Retrieving examples.} A retrieval request can specify room counts and a footprint, or describe the desired program in text. Exact room-count filters restrict eligibility before ranking. Structured queries combine footprint similarity with room-program similarity; footprint comparison considers right-angle rotations. Text queries use the available function, shape, and dimension descriptors. The Planner can also request random eligible examples. Each request returns up to its requested limit, suppresses previously seen identifiers and duplicate plan content, and records any shortfall. Retrieved geometry informs the new proposal.

\textbf{Measuring corpus evidence.} The Manager's measurement program is a bounded expression over a frozen eligible corpus. The query language supports room-function and exact whole-plan-count filters, together with measurements of counts, areas, dimensions, aspect ratios, or area shares. A restricted interpreter executes those measurements and returns distributions and coverage for the Manager to summarize. For example, a bedroom-area-share query conditioned on two-bedroom plans measures each eligible bedroom's area divided by that plan's total room area. Count distributions weight plans and include zero counts; geometric distributions weight measured rooms. Distribution summaries include sample count, extrema, median, and selected percentiles. Coverage records the number measured relative to the eligible population.

Corpus construction excludes designated source identifiers and duplicate content before measurement. The stored corpus identity and source hashes bind answers to that evidence. For uncalibrated CubiCasa5K coordinates, queries use dimensionless area shares and aspect ratios. The resulting answers retain their conditions and coverage and supply advice for unspecified choices.

\section{Additional Evaluation Diagnostics and Aggregation}
\label{supp:evaluation}

The main text defines the geometric-validity, experimental usability, and requirement-alignment scores used for comparison. The diagnostics below provide further shape and circulation evidence; the general usability score permits partial evidence outside fixed-category comparisons.

\subsection{Geometric Diagnostics}

For footprint \(B\), rooms \(P_i\), room union \(U\), and walls and shafts \(W\), we check room validity, positive area, and connectedness, and measure
\[
\begin{aligned}
e_{\mathrm{overlap}}&=\frac{\sum_i|P_i|-|U|}{|B|},\\
e_{\mathrm{outside}}&=\frac{|U\setminus B|}{|B|},\\
e_{\mathrm{uncovered}}&=\frac{|B\setminus(U\cup W)|}{|B|}.
\end{aligned}
\]

Overlap and area outside the footprint count as defects beyond numerical tolerance; uncovered area is descriptive unless an upper limit is specified. For the geometric-validity score in Section 5.1, selected area errors are evaluated after tolerance and converted to scores as \(1-\min(1,e_m)\). Geometry is scored as returned.

The implemented default check families are rooms, overlap, outside area, and openings. The room score is the fraction of room instances with valid, positive-area, connected geometry. The opening score is the fraction of declared doors, openings, and windows passing their geometric checks; with no declared openings, that family scores one, while access and window availability remain separate questions. Uncovered area enters the score only when explicitly selected with an upper limit.

For a normalized area error \(e_m\), let \(\epsilon\) be the area-ratio tolerance and \(b_m\) the permitted limit (zero for overlap and outside area). The implementation uses
\[
 e_m^{\mathrm{tol}}=
 \begin{cases}0,&e_m\leq b_m+\epsilon,\\e_m,&e_m>b_m+\epsilon,\end{cases}
 \qquad g_m=1-\min(1,e_m^{\mathrm{tol}}).
\]
Tolerance determines whether the raw error is counted in full. The default area-ratio tolerance is \(10^{-8}\). These defaults describe the evaluator; any experiment-specific overrides belong to its frozen policy.

For additional geometric diagnosis, we report overlap relative to summed room area, outside area relative to room-union area, unassigned area including walls, convexity, boundary simplicity, aspect ratio, and compactness. We also measure relative-clearance retention and fragmentation under morphological opening~\cite{serra1982morphology}. Physical-clearance checks require calibrated scale and width thresholds.

\subsection{Opening Support and Shape Profiles}

An opening must have a nonzero segment and resolvable references. An interior passage connects two rooms; an exterior passage connects a room to the exterior. Explicit host and connection references take precedence. When both are absent, endpoints can be inferred from boundaries that support the entire segment. Support means that the full segment lies within the numerical tolerance of the relevant room boundaries and, for an exterior connection, the footprint boundary. A declared wall host is checked against its geometry as well. Unknown references, unsupported segments, and positive-length overlap between openings are reported as defects. A configured wall-gap allowance expands the support tolerance. Physical door clearance is assessed separately.

For a connected valid room polygon \(P\), let \(\operatorname{hull}(P)\) be its convex hull, \(|P|\) its area, and \(L(P)\) its perimeter. The descriptive shape measures are
\[
\begin{aligned}
 \operatorname{convexity}(P)&=|P|/|\operatorname{hull}(P)|,\\
 \operatorname{simplicity}(P)&=L(\operatorname{hull}(P))/L(P),\\
 \operatorname{compactness}(P)&=4\pi|P|/L(P)^2.
\end{aligned}
\]
These describe indentation and boundary shape separately from the fixed usability aggregate.

For relative scale \(\rho\), let \(r=\rho\sqrt{|P|}\), \(D_r\) be a disk of radius \(r\), and \(K_r=P\ominus D_r\) the eroded room core. With \(\oplus\) denoting dilation, define the opened region \(O_r=(K_r\oplus D_r)\cap P\). Relative-clearance retention is \(|O_r|/|P|\). If \(K_{r,j}\) are the nonempty connected components of \(K_r\), core fragmentation is
\[
 1-\frac{\max_j|K_{r,j}|}{\sum_j|K_{r,j}|}.
\]
An empty core yields zero retained area; fragmentation is defined for nonempty cores. The default relative radii use \(\rho\in\{0.02,0.05,0.10\}\); they describe thin extensions and narrow connections relative to room size, independently of physical scale.

\subsection{Circulation and Declared Connectivity}

We form an undirected, unweighted room graph from deduplicated passages, excluding geometrically invalid passages for residential scores. A separate declared-connectivity profile evaluates the topology specified by passage room references. For entrance rooms \(S\), shortest-path distance \(d\), and \(n\) rooms, entry reachability and harmonic accessibility are

\[
R_{\mathrm{entry}}=\frac{|\{v:d(S,v)<\infty\}|}{n},\;
H_{\mathrm{entry}}=\frac1n\sum_v\frac1{1+d(S,v)}.
\]

Here \(d(S,v)=\min_{s\in S}d(s,v)\); entry rooms have distance zero, and unreachable rooms contribute zero to both scores while remaining in the denominator. Windows never create access edges.

For incomplete RPLAN interior-passage annotations, adjacency inference adds an assumed edge only when rooms share a boundary segment of positive length and their interiors do not overlap beyond tolerance. Corner contact creates no edge. Complete passage annotations disable this augmentation. CubiCasa5K uses annotated passages unless the evaluation policy explicitly enables inference. Inferred edges are recorded separately as assumed room connections. Door width and physical clearance require geometric evidence.

Let \(\mathcal G\) be the resulting room graph, \(P_{\mathrm{priv}}\) its private-room nodes, and \(\mathcal Q\) the unordered room pairs connected in \(\mathcal G\). Circulation intrusion is
\[
 I_{\mathrm{priv}}=\frac{1}{|\mathcal Q|}
 \sum_{\{a,b\}\in\mathcal Q}
 \mathbf1\!\left[
 a\not\leftrightarrow b\text{ in }
 \mathcal G\setminus(P_{\mathrm{priv}}\setminus\{a,b\})
 \right].
\]
Endpoints are retained even when private. For a nonempty set of connected pairs, the normalized score is \(1-I_{\mathrm{priv}}\). This tests whether every route requires private intermediate rooms; a longer route avoiding private rooms is sufficient to avoid a penalty.

Pair reachability, entrance depth, integration~\cite{hillier1984space}, and betweenness~\cite{freeman1977betweenness} are descriptive.

Privacy depth, functional distances, room adequacy, window ratios, and object obstruction provide further functional diagnostics. Disk-clearance checks require calibrated scale and width thresholds. The declared-connectivity profile removes private rooms and tests whether initially entry-reachable shared destinations remain reachable, reporting initially unreachable destinations separately.

\subsection{Additional Graph Diagnostics}

The graph diagnostics use the same room nodes and declared passage policy as the access scores. Pair reachability is the number of connected unordered room pairs divided by \(n(n-1)/2\), for \(n>1\). Mean entrance depth averages nearest-entry distances when every room is reachable.

For a connected graph with \(n>2\), define mean depth \(\operatorname{MD}(v)\), relative asymmetry \(\operatorname{RA}(v)\), and the Hillier--Hanson normalization \(D_n\) as
\[
\begin{aligned}
 \operatorname{MD}(v)&=\frac{\sum_{u\ne v}d(v,u)}{n-1},\\
 \operatorname{RA}(v)&=\frac{2(\operatorname{MD}(v)-1)}{n-2},\\
 D_n&=\frac{2\{n[\log_2((n+2)/3)-1]+1\}}{(n-1)(n-2)}.
\end{aligned}
\]
For nonzero relative asymmetry, integration is \(D_n/\operatorname{RA}(v)\); a mean integration score requires finite values for all rooms.

Let \(\sigma_{ab}\) be the number of shortest paths between rooms \(a,b\), and \(\sigma_{ab}(v)\) the number passing through \(v\) as an intermediate node. Normalized betweenness is
\[
 \operatorname{BC}(v)=\frac{2}{(n-1)(n-2)}
 \sum_{\substack{a<b\\a,b\ne v}}
 \frac{\sigma_{ab}(v)}{\sigma_{ab}}.
\]
Disconnected pairs contribute zero, and graphs with at most two nodes receive zero betweenness. A private room's high betweenness describes frequent shortest-path transit; the intrusion score separately tests whether any private-free route exists. Privacy depth is the mean entrance depth of private rooms minus that of shared rooms, available when both groups have complete depth measurements. These diagnostics remain separate from the normalized metrics selected for usability.

\subsection{Metric Normalization and Available Evidence}

The accessibility category averages entry reachability and harmonic accessibility. Efficiency uses the mean room-area score \(\min(1,a_i/a_i^{\min})\), the mean aspect-ratio score \(\min(1,r_i^{\max}/r_i)\), and the circulation-share score \(\min(1,c^{\max}/c)\). Here \(a_i\) is physical room area, \(r_i\) is the long-to-short-side ratio of its bounding rectangle (minimum rotated rectangle for nonrectangular rooms), and \(c\) is circulation-room area divided by total room area. The corresponding thresholds are supplied by policy and may depend on room function. With a configured circulation limit, zero circulation share scores one.

Functional relationships use configured source and destination function groups and a maximum graph distance. Each applicable rule scores the fraction of source rooms whose nearest destination is within that distance; rule weights combine these fractions. Circulation intrusion supplies the other functional score. The window score is the fraction of habitable rooms with a supported exterior window. Window descriptors report opening length or area.

Furniture containment and overlap scores first aggregate within each host room, then average the room scores equally. Containment measures the fraction of assigned furniture area inside its host; overlap measures the fraction of items free of prohibited same-room intersections. Furniture access uses the fraction of items with a reachable side under the clearance model, also averaged across rooms. Door clearance scores the fraction of annotated passage segments unobstructed by furniture.

Physical area and clearance scores require calibrated units and configured thresholds. The clearance model erodes rooms and expands obstacles by half the required passage width, then checks routes between opening approaches and free-space components. Relative shape diagnostics instead use radii scaled by the square root of room area.

\subsection{General and Experimental Usability}

We aggregate usability in two stages: metrics within each category, then categories within a plan. Let \(s_m(F)\in[0,1]\) be a normalized metric score, \(A_c(F)\) the enabled metrics with available scores in category \(c\), and \(\mathcal H_F\) the categories with an available category score and positive weight \(w_c\). The general usability score averages available evidence:

\[
\begin{aligned}
S_c(F)&=\frac{1}{|A_c(F)|}\sum_{m\in A_c(F)}s_m(F),\\
U(F)&=\frac{\sum_{c\in\mathcal H_F}w_cS_c(F)}
{\sum_{c\in\mathcal H_F}w_c},
\end{aligned}
\]

The five categories cover accessibility; efficiency (area adequacy, aspect ratio, and circulation share); functional relationships and private-room transit; window availability; and furniture containment, overlap, access, and door clearance. Default category weights are \(w_c=1\). Geometric and physical validity are assessed separately.

Experiments use an equal-weight mean over a fixed category set \(\mathcal H^\star\), with the same evaluation policy across methods. The experimental score \(U_{\mathrm{exp}}\) requires scores for every selected category:

\[
U_{\mathrm{exp}}(F)=
\dfrac{1}{|\mathcal H^\star|}\displaystyle\sum_{c\in\mathcal H^\star}S_c(F)
\]

A comparison's evaluation policy specifies the selected categories, enabled metrics, passage assumptions, entrances, function groups, thresholds, weights, and scale. These choices define which evidence contributes to the score.

\subsection{Operational Requirement Predicates}

The evaluator checks edit completion using geometry and identifiers. Room counts use the declared function mapping and exclude doors, windows, and furniture. An instance-specific edit resolves its target by persistent room identifier. A function-based placement request without an identifier requires a unique matching room.

For half-plane placement, let \((x_c,y_c)\) be the room centroid and \((x_0,y_0,x_1,y_1)\) the axis-aligned bounds of the footprint. The relative coordinates are
\[
 \xi=\frac{x_c-x_0}{x_1-x_0},\qquad
 \upsilon=\frac{y_c-y_0}{y_1-y_0}.
\]
The drawing convention has \(x\) increasing rightward and \(y\) downward. Left/right placement tests \(\xi\leq1/2\) or \(\xi\geq1/2\); upper/lower placement tests \(\upsilon\leq1/2\) or \(\upsilon\geq1/2\). These predicates locate the room centroid in drawing coordinates.

Footprint preservation checks the area of the symmetric difference between the returned and required boundaries against \(10^{-8}|B|\). Entrance preservation resolves each annotated entrance by identifier and requires its stored segment geometry to remain unchanged. Resize predicates compare measured area against the target anchored to the starting plan, with tolerance \(10^{-8}\) times the starting area. Each annotated predicate has equal weight within its requested or retained set; the empty-set convention is one. These checks define the measurable annotated task, while the Validator's natural-language assessment can also discuss requirements outside that predicate vocabulary.

\section{Generation Inputs and Published Score Sources}
\label{supp:briefs}

\textbf{Generation briefs and input variants.} The generation comparison in main-text Table 4 uses a fixed building footprint and entrance. Base supplies these constraints together with room adjacency and inventory; Base + spatial details additionally supplies coarse room locations and room-size information, as summarized in Table~\ref{supp:input-variants}. Available dataset-specific attributes include RPLAN entrance coordinates and aspect ratios, and CubiCasa5K area shares, wall gaps, furniture sizes, and furniture-to-room membership. The comparison condition determines which attributes are disclosed; target polygons and drawings remain private. Physical-scale-dependent checks require independently calibrated scale.

\begin{table*}[t]
\centering
\small
\renewcommand{\arraystretch}{1.12}
\caption{Information supplied to the two CoPlan input variants.}
\label{supp:input-variants}
\begin{tabularx}{\textwidth}{>{\raggedright\arraybackslash}p{0.23\textwidth}*{5}{>{\raggedright\arraybackslash}X}}
\toprule
CoPlan input variant & Footprint and entrance & Adjacency & Room inventory & Coarse location & Room size \\
\midrule
Base & \(\checkmark\) & \(\checkmark\) & \(\checkmark\) &  &  \\
Base + spatial details & \(\checkmark\) & \(\checkmark\) & \(\checkmark\) & \(\checkmark\) & \(\checkmark\) \\
\bottomrule
\end{tabularx}
\end{table*}

Main-text Table 4 reports both CoPlan variants on RPLAN and Base + spatial details on CubiCasa5K. External baseline rows retain their paper-reported input settings. Their category indicates whether location and size information is available, including information expressed in text or recoverable from geometry.

The LLM generation baselines are \textbf{DirectGen} (one-shot generation) and \textbf{SelfRefine} (single-agent revision with fixed examples, rendered views, and spatial measurements under a matched revision budget). Both receive Base + spatial details.

\textbf{Sources of Table 4 scores.}

External baseline scores are paper-reported values, including later evaluations of earlier methods. Main-text Table 4 reports micro-averaged IoU where available and otherwise the single IoU reported by the method; all IoU values are percentages. Table~\ref{supp:score-sources} identifies the sources and settings for the listed values, retaining original uncertainty where available. Source abbreviations are H = HouseMind and F = FMLM. Scores within a method's row can come from different evaluation settings, with source-specific splits, conditioning, rendering, graph construction, and aggregation.

\begin{table*}[t]
\centering
\small
\renewcommand{\arraystretch}{1.12}
\caption{Reporting sources and settings for Table 4.}
\label{supp:score-sources}
\begin{tabularx}{\textwidth}{>{\raggedright\arraybackslash}p{0.32\textwidth}>{\raggedright\arraybackslash}X}
\toprule
Method / Table 4 entries & Reporting source and setting \\
\addlinespace[2pt]
\midrule
Graph2Plan: IoU 80.0 & Graph2Plan~\cite{hu2020graph2plan}, Section 6.6: room-box IoU 0.80 after refinement and postprocessing, displayed as a percentage. \\
\addlinespace[2pt]
Graph2Plan: GED 3.43, source F & FMLM~\cite{shiohara2026fml}, Table 5: boundary-and-graph conditioning, ALL room counts. \\
\addlinespace[2pt]
HouseDiffusion: GED 2.5 \(\pm\) 0.0, FID 9.5 \(\pm\) 0.1 & HouseDiffusion~\cite{shabani2023housediffusion}, Table 1: eight-room RPLAN test group; compatibility is modified GED and diversity is FID. \\
\addlinespace[2pt]
Tell2Design: IoU 54.3 & Tell2Design~\cite{leng2023tell2design}, Table 2: artificial-instruction warm-up followed by human-instruction fine-tuning, with boundary input. \\
\addlinespace[2pt]
Tell2Design: GED 6.94, FID 30.5, source H & HouseMind~\cite{qin2026housemind}, Table 2: generation on its RPLAN-derived benchmark. \\
\addlinespace[2pt]
ChatHouseDiffusion: IoU 60.6 & ChatHouseDiffusion~\cite{qin2024chathousediffusion}, Table 2: moonshot-v1-8k text parsing, Tell2Design prompts and contour boundaries. \\
\addlinespace[2pt]
ChatHouseDiffusion: GED 2.36, FID 11.3, source H & HouseMind~\cite{qin2026housemind}, Table 2: generation on its RPLAN-derived benchmark. \\
\addlinespace[2pt]
FMLM: IoU N/A, GED 1.24, FID 14.2 & FMLM~\cite{shiohara2026fml}, Table 5: boundary-and-graph conditioning, ALL room counts. \\
\addlinespace[2pt]
CARD, template text: IoU 89.0, FID 7.65 & CARD~\cite{zeng2025card}, Table 2. The original micro-averaged IoU of 0.89 is displayed as a percentage. \\
\addlinespace[2pt]
VectorFloorSeg: IoU 62.5 & VectorFloorSeg~\cite{yang2023vectorfloorseg}, Table 2: CubiCasa test mIoU in the ResNet-101 comparison group. \\
\addlinespace[2pt]
\bottomrule
\end{tabularx}
\end{table*}

\textbf{FMLM IoU exclusion.} FMLM reports IoU between the interior of the supplied footprint and the union of generated room regions (Section 4.1). This measures footprint coverage and ignores internal room divisions and labels. Different room arrangements can therefore achieve the same high score. Its reported 97.59\% is not comparable to room-box or semantic room IoU and is marked N/A in Table 4; GED and FID retain their reported values. Source: FMLM~\cite{shiohara2026fml}, Section 4.1 and Table 5.

The retained IoU entries use the reporting paper's definition, including micro-averaged IoU, room-box IoU, or semantic mIoU.

\section{IFCD Protocol and Interpretation of Reported Scores}
\label{supp:protocols}

\subsection{Starting States and Evaluation Information}

Main-text Table 2 uses 200 cases per dataset, with 100 original dataset starts and 100 generated starts containing deviations from the supplied instructions. A starting plan is the state to revise. Its geometry can represent an intermediate design. The supplied brief and instruction define the active requirements, including preservation constraints.

Partial briefs retain the footprint, units, allowed functions, visible room counts, and at most one placement requirement. The subsequent instruction supplies an unmet withheld count or placement, explicitly corrects an earlier requirement, or requests an area change of at least 20\% from the starting area. Each method receives the same starting plan and available requirements. Private annotations encode the checks used for evaluation. Reference-free scoring compares the returned design with the active requirements.

For a resizing instruction, let \(a_0\) be the selected room's area in the fixed starting plan and \(f\) the requested factor. The target is \(fa_0\): an enlargement passes when the returned area is at least that target, and a reduction passes when it is at most that target, subject to numerical tolerance. For example, a request to enlarge by 20\% uses \(1.2a_0\) throughout all repair rounds. Count predicates test the specified room function and count; placement predicates test the annotated region and target room or function. Explicitly superseded constraints are removed from the retained set before retention is measured. Footprint and annotated-entrance preservation remain separate retained checks.

\clearpage
\makeatletter
\global\@colroom\@colht
\global\vsize\@colht
\makeatother
\begingroup
\raggedbottom
\subsubsection{Worked IFCD Revision}
\label{supp:worked-ifcd}

We trace a recorded revision of RPLAN case 21138 with an empty cross-task memory snapshot. The example connects the supplied instruction, task-local memory, coordinated geometry changes, feedback, and post-run evaluation.

\textbf{Agent-visible inputs.} The starting brief requires two bedrooms and one kitchen, living room, bathroom, and balcony. It fixes the footprint, allowed room functions, and the identifier and segment geometry of \texttt{entrance\_door}. The new instruction is:
\begin{quote}
\small
``Increase bedroom room\_01's area by at least 20\% relative to this starting plan. Keep its ID and function, and keep every required room count unchanged. Keep the outer boundary and all other earlier requirements unchanged.''
\end{quote}
The starting bedroom \texttt{room\_01} has rectangle coordinates \([12900,2300,17900,8600]\). Its area \(a_0=31.50\times10^6\) in squared stored-coordinate units fixes the target at \(1.2a_0=37.80\times10^6\) throughout repair.

\textbf{Requirement update and memory.} This instruction adds an area requirement: \(\Delta_1^-=\varnothing\), and \(C_1\) retains \(C_0\) while adding \(\operatorname{area}(\texttt{room\_01})\geq1.2a_0\). ASM records the brief at instruction version 0 and the amendment at version 1. Both instructions appear in mandatory Planner context. A task-local requirement record citing the amendment is also stored during the run. The two candidate revisions below share instruction version 1.

\newpage
\textbf{Proposal and localized feedback.} The Planner identifies \texttt{room\_01} and the adjoining living room \texttt{room\_05} as the change set. It moves their shared partition leftward from \(x=12900\) to \(x=11900\) over \(2300\leq y\leq6500\), updating both polygons. The bedroom reaches \(35.70\times10^6\), only 13.3\% above \(a_0\). The Refiner reports the shortfall against the fixed \(37.80\times10^6\) target and identifies \texttt{room\_01}. This proposal stops before Validator assessment. Its failed revision and Refiner feedback enter the next Planner's memory context.

\textbf{Repair and acceptance.} The next proposal moves the same partition to \(x=11000\), again updating both room polygons. The bedroom reaches \(39.48\times10^6\approx1.2533a_0\). The other four room records, footprint, and entrance segment remain unchanged. The Refiner and Validator report no errors, validation matches instruction version 1, and the Planner accepts the returned candidate.

\begin{center}
\small
\setlength{\tabcolsep}{4pt}
\begin{tabular}{@{}lcc@{}}
\toprule
State & Area / \(a_0\) & Resize met? \\
\midrule
Starting plan & 1.0000 & No \\
First proposal & 1.1333 & No \\
Returned revision & 1.2533 & Yes \\
\bottomrule
\end{tabular}
\end{center}

\textbf{Private evaluation.} After the run, the evaluator applies the annotated resize predicate and nine retained checks: units, footprint, allowed functions, five function-count constraints, and entrance preservation. The resize predicate and all retained checks pass. The recorded room, overlap, outside-area, and opening check families each score one, giving \(E_1=R_1=G_1=A_1=1\). These predicate annotations and scores remain outside the agent context; the agents receive the brief, instruction, candidate geometry, and workflow feedback. The trace shows how preserving a requirement can coexist with changing neighboring geometry: the living-room boundary changes, while its required function and count persist.
\clearpage
\endgroup

\subsection{Comparison Conditions and Learning Checkpoints}

All LLM components use OpenAI's GPT-6 Luna, as in main-text Section 6.2. DirectEdit receives the initial brief, starting plan, instruction, design rules, and fixed examples, and returns one revision. SelfRefine uses a continuing design context with rendered views and measurements under the matched revision budget. HistoryPlan, LedgerPlan, and CoPlan share the workflow and supplied interaction evidence, changing how context is maintained: chronological history, a summary with an active-requirement ledger, or ASM. The limit of five revision rounds per instruction applies to the iterative methods. The number of rounds is distinct from the number of LLM calls because a workflow round can invoke multiple agents.

Cross-task memory is disabled for the 200-case comparison, while CoPlan retains task-local reconciliation and revision evidence. Main-text Table 3 instead uses 180 source cases to collect experience and the same 20 held-out cases to test snapshots after 0, 60, 120, and 180 source-task attempts. Source and test cases are disjoint by building and source identity. Collection follows three orders of the source cases; each test starts with independent task-local state and a frozen snapshot, and test episodes do not update reusable memory. The zero-task condition removes cross-task experience while retaining task-local reconciliation. These checkpoints measure transfer to independent edits.

The representation comparison in main-text Table 5 uses 50 held-out paired cases per dataset, balanced between resizing and relocation, with memory disabled. Reference examples and revision budgets are fixed, and each representation is applied consistently across prompts, outputs, and tools. Object-associated relations store derived adjacency, direction, and containment fields beside their spatial objects. The list representation moves the same values into separate records containing the object identifier, relation name, and relation value. Identifiers, types, geometry, functions, instructions, rendered views, and mandatory host/connection references remain available in both representations. This changes the organization of relational evidence while retaining its content.

\subsection{Failure and Score Definitions}

Let \(N\) be the number of scheduled cases and \(z_i=1\) indicate that case \(i\) has no measurable returned plan. Failure rate is \(N^{-1}\sum_i z_i\). Failed cases receive zero for requested-edit satisfaction, retention, geometric validity, acceptability, and usability and remain in the denominator of reported means. Measurable plans with defects receive their computed graded scores. Workflow acceptance, graded acceptability, and output measurability are distinct outcomes.

Acceptability is computed per case as \((E_i+R_i+2G_i)/4\). Usability follows the fixed-category policy.

\section{External LLM Assessment of Layout Pairs}
\label{supp:quality}

Main-text Section 7.3 compares 30 reviewed pairs: 10 geometric-defect pairs, 10 access/privacy-defect pairs, and 10 valid-redesign pairs under a common brief. The external judge is separate from the Validator used during revision. It receives the brief, consistently scaled rendered views, and geometry and semantic annotations, including room and opening identifiers. Changes are verified through spatial measurements and manual inspection under fixed passage policies, thresholds, and access conditions. Door-supported connectivity and inferred adjacency are distinguished. Construction labels, reference identities, and deterministic evaluator scores are withheld.

For each plan, the judge assesses brief satisfaction, geometry, access, and privacy with a pass, fail, or uncertain verdict and an evidence-based reason. It also assigns an overall quality score from 0 to 10: 0 denotes unusable, 5 partly satisfactory with substantial limitations, and 10 satisfaction of the brief with coherent geometry and practical organization. Access judgments use the supplied door evidence.

The paired assessment procedure presents both A/B orders, maps scores back to the original and modified plans, and averages available valid judgments. Geometry and usability are evaluated independently of the judge; paired usability differences require both layouts to be scorable under the same selected categories. The pair report retains absolute scores and modified-minus-original differences.

{\small
\bibliographystyle{ieeenat_fullname}
\bibliography{main}
}